\documentclass[letterpaper,journal]{IEEEtran}
\usepackage{graphicx}
\usepackage{amsmath,amsfonts}
\usepackage{amssymb}
\usepackage{booktabs}
\usepackage{tabularx}
\usepackage{array}
\usepackage[table]{xcolor}
\usepackage{multirow}
\usepackage{algorithmic}
\usepackage{algorithm}
\usepackage{textcomp}
\usepackage{stfloats}
\usepackage[hyphens]{url}
\usepackage{cite}
\usepackage[hidelinks]{hyperref}

\title{Mechanism-Aware Cognitive Recalibration for Cold-Start Cognitive Diagnosis}

\author{Shanshan Wang, Jiaxin Pang, Xun Yang, Xiaowei Fu,  Mengzhu Wang, Xingyi Zhang%
\thanks{Shanshan Wang and Jiaxin Pang are with the State Key Laboratory of Opto-Electronic Information Acquisition and Protection Technology, the Institute of Physical Science and Information Technology, Anhui University, Hefei, Anhui, China (e-mail: wang.shanshan@ahu.edu.cn; Q24301225@stu.ahu.edu.cn).}
\thanks{Xun Yang is with the Department of Electronic Engineering and Information Science, University of Science and Technology of China, Hefei, Anhui, China (e-mail: hfutyangxun@gmail.com). }
\thanks{Xiaowei Fu is with the School of Computing and Artificial Intelligence, Southwest Jiaotong University, Chengdu, Sichuan, China (e-mail: fxw@swjtu.edu.cn). Xiaowei Fu is the corresponding author.}

\thanks{Mengzhu Wang is with the School of Artificial Intelligence, Hebei University of Technology, Tianjin, China (e-mail: dreamkily@gmail.com). }
\thanks{Xingyi Zhang is with the School of Computer Science and Technology, Anhui University, Hefei, Anhui, China (e-mail: xyzhanghust@gmail.com).}
}

\begin{document}

\maketitle
\begin{abstract}
Cognitive Diagnosis (CD) is crucial for intelligent education, yet the continuous influx of new exercises poses a strict zero-shot exercise cold-start challenge to existing diagnostic systems. Recent methods leverage Large Language Models (LLMs) to bridge this gap, but they remain limited by two diagnostic-specific biases. Consider that each interaction involves two entities, \textit{i.e.}, students and exercises. On the one hand, for the student-side, prematurely converting historical interactions into textual profiles compresses fine-grained continuous cognitive evidence into coarse semantic descriptions. On the other hand, for the exercise-side, directly using LLM-derived representations may introduce surface-similarity bias, where superficial textual cues overshadow the underlying cognitive mechanisms driving student responses. To address these limitations, we propose Mechanism-Aware Cognitive Recalibration (MACR), a behavior-based framework for zero-shot cognitive diagnosis. Firstly, MACR learns continuous student anchors that are metric-preserving from historical response logs, preserving fine-grained cognitive variation without textualizing student states. Secondly, instead of employing LLMs as direct diagnosticians, our MACR leverages their semantic priors and applies behavior-based contrastive recalibration. This transforms exercise semantics into mechanism-aligned measurement variables, thereby reducing surface-similarity bias. Finally, MACR introduces parallel-form reliability inference at the student--exercise level, which estimates prediction stability across semantically equivalent variants to mitigate wording-induced instability. Experiments show that MACR consistently outperforms state-of-the-art baselines while alleviating LLM-induced bias, improving semantic robustness, and maintaining efficient inference for new exercises.
\end{abstract}


\section{Introduction}
\begin{figure}[t]
\centering
\includegraphics[width=1\columnwidth]{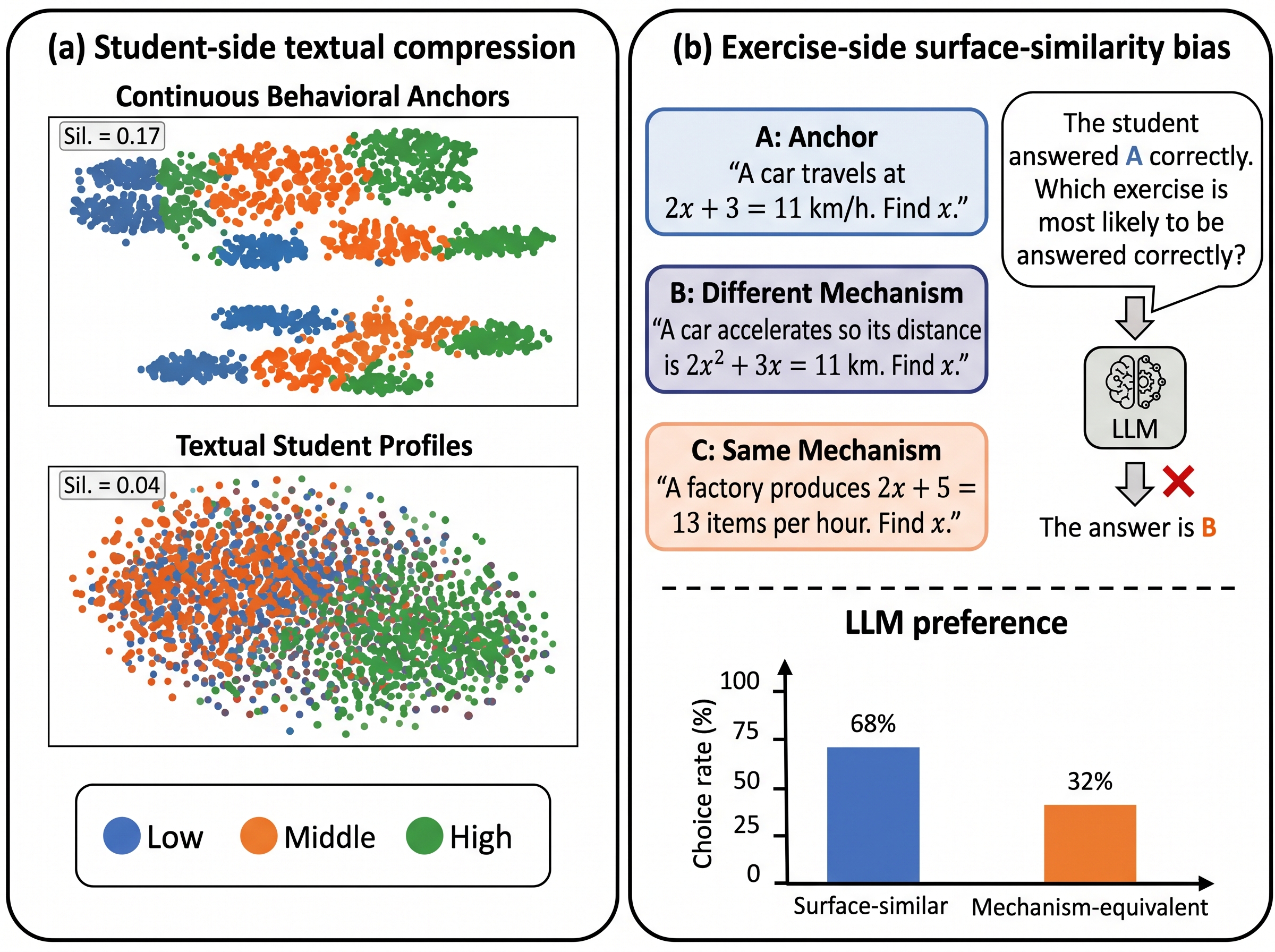}
\caption{Empirical evidence of two language-centric biases in zero-shot cognitive diagnosis. (a) Compared with continuous behavioral anchors (upper, $\text{Sil.}=0.17$), textual student profiles (lower, $\text{Sil.}=0.04$) exhibit weaker geometric separability across student mastery levels. (b) An illustrative algebraic example and aggregate results on Qwen2.5-7B show that the LLM is misled by shared surface narratives (``car travel'' in $A$ and $B$, quadratic $2x^2+3x=11$) rather than identifying the mechanism-equivalent linear equation ($C$, $2x+5=13$).}
\label{figs:motivation}
\end{figure}
Cognitive Diagnosis (CD) is a core component of intelligent education systems that aims to infer the latent knowledge states of students from historical learning interactions~\cite{dina_ref,decarlo2011cognitive,ncd_ref}. Accurate diagnosis supports downstream applications such as personalized exercise recommendation, computerized adaptive testing, and adaptive learning~\cite{huang2019enriching,bi2020quality,corbett1994knowledge,piech2015deep,zhang2017dynamic,ghosh2020context,2024Dual,2025Learning}. However, the continuous emergence of new exercises poses a zero-shot cold-start challenge: target exercises arrive without historical student responses, making it difficult for traditional cognitive diagnosis models (CDMs) to estimate reliable exercise parameters~\cite{gao2023techcd,LRCD,LMCD}.

Recent studies introduce Large Language Models (LLMs) to alleviate the zero-shot cold-start problem by exploiting their rich semantic priors~\cite{brown2020language,touvron2023llama,dubey2024llama}. However, most existing LLM-based methods still formulate zero-shot CD largely as a language-space alignment problem. For example, LRCD \cite{LRCD} constructs textual cognitive profiles for educational entities and maps them to a unified language space. KCD \cite{KCD} uses LLMs to generate textual summaries of students' cognitive statuses and exercise attributes. LMCD \cite{LMCD} further performs token-level semantic-cognitive fusion by concatenating student tokens with exercise texts in the LLM hidden space. Although language priors are useful, CD is fundamentally grounded in continuous student states and student--exercise interaction patterns, not merely a text-understanding task. We formalize the overreliance on language-space representations for diagnosis as the \textbf{Language-Centric Cognitive Fallacy}, in which coarse linguistic descriptions are treated as diagnostically sufficient and surface semantic proximity is conflated with cognitive-mechanism equivalence.

As shown in Fig.~\ref{figs:motivation}, the above fallacy induces two diagnosis-specific biases. On the student side, it causes \textbf{textual compression of cognitive evidence}, which compresses fine-grained continuous variation and degrades personalized diagnosis. To examine this effect, Fig.~\ref{figs:motivation}(a) visualizes two representations of the same students using t-SNE: Continuous Behavioral Anchors learned from response patterns (upper panel) and Textual Student Profiles (lower panel). Different colored dots represent different levels of mastery, and Sil. denotes the silhouette coefficient, with a larger value indicating clearer within-group compactness and between-group separation. The value of Sil. decreases from 0.17 to 0.04, showing that textual profiling substantially weakens the separability of the group between mastery levels preserved by continuous anchors. On the exercise side, the language-centric cognitive fallacy leads to \textbf{surface similarity bias in exercise representation}, where superficial textual patterns rather than underlying cognitive mechanisms (\textit{e.g.}, algebraic operation structures) dominate the model's judgment, severely misleading zero-shot inference. To quantify this effect of surface-similarity, we construct exercise triplets containing an anchor $A$, a candidate similar on the surface but different in mechanism $B$ (quadratic \textit{vs.} linear), and a candidate different on the surface but equivalent in mechanism $C$ (both linear). Given that anchor $A$ is answered correctly, Qwen2.5-7B is asked which candidate is more likely to be answered correctly. As shown in Fig.~\ref{figs:motivation}(b), it favors the surface similar candidate $B$ in 68\% of cases, revealing an overreliance on surface similarity~\cite{mccoy2019right,geirhos2020shortcut,niven2019probing}. This mismatch suggests that LLM semantics should be transformed into behavior-based measurement variables and calibrated by response patterns, rather than used as final representations.

To address language-centric biases in zero-shot CD, we propose \textbf{MACR}, a \textbf{M}echanism-\textbf{A}ware \textbf{C}ognitive \textbf{R}ecalibration framework that transforms LLM-derived semantic priors into behavior-based cognitive representations through a three-stage pipeline. First, to tackle student-side textual compression, MACR introduces the Metric-Preserving Student Anchoring module, which learns non-linguistic continuous student anchors directly from historical responses. These anchors bypass textual profiling and preserve fine-grained student-side cognitive evidence in a continuous metric space. Second, to mitigate exercise-side surface-similarity bias, MACR performs Behavior-Grounded Exercise Recalibration: rather than treating the LLM as a direct diagnostician, it projects LLM output into measurement variables. These variables interact with student anchors to induce student-wise response distributions. Then, behavior-guided contrastive calibration encourages mechanism-equivalent exercises to produce similar measurement variables and response distributions, while separating surface-similar but cognitively distinct exercises in both spaces. Finally, to reduce wording-induced uncertainty under single-phrasing inference, MACR introduces Parallel-Form Reliability Inference at the student--exercise level. By estimating prediction stability across semantically equivalent variants, MACR down-weights unstable predictions and yields more robust zero-shot diagnostic results. In general, the main contributions are summarized as follows.
\begin{itemize}
\item We identify the \textbf{Language-Centric Cognitive Fallacy} in LLM-based zero-shot cognitive diagnosis and decouple it into two diagnosis-specific biases: student-side textual compression of cognitive evidence and exercise-side surface-similarity bias.

\item We propose MACR, a mechanism-aware framework that integrates metric-preserving student anchoring, behavior-based exercise recalibration, and parallel-form reliability inference in a unified behavior-based paradigm.

\item Extensive experiments on real-world datasets show that MACR outperforms SOTA baselines in zero-shot CD and alleviates LLM-induced representational bias.
\end{itemize}

\section{Related Work}

\subsection{Cognitive Diagnosis and Cold-Start Challenges}
Cognitive Diagnosis Models (CDMs) aim to infer students' latent knowledge profiles from interaction logs~\cite{dina_ref,decarlo2011cognitive}. Classical psychometric frameworks such as IRT~\cite{rasch1960probabilistic}, MIRT~\cite{reckase2009multidimensional} and DINA~\cite{dina_ref} govern response probabilities through strictly monotonic or logistic formulations. Deep CDMs, including NeuralCD~\cite{ncd_ref}, KaNCD~\cite{wang2020kancd}, and relation-aware models~\cite{gao2021rcd,0TypiCD,2024Boosting,2023Self}, enhance diagnostic expressiveness by incorporating neural interactions and concept graphs. However, these paradigms fundamentally adhere to a collaborative-filtering formulation: reliable estimation of exercise parameters requires abundant observed student responses~\cite{gao2023techcd}. Consequently, they struggle under zero-shot cold-start scenarios, where new exercises arrive without any historical interaction logs. To alleviate this, structural transfer methods like TechCD~\cite{gao2023techcd} and non-interactive exercise modeling~\cite{yao2023noninteractive,wang2025dynamic} propagate cognitive embeddings via concept topological proximity. However, they remain topology-dependent and cannot reliably infer fine-grained cognitive requirements when target exercises lack relational connectivity or historical responses.

\subsection{LLMs in Educational Assessment and Diagnostic Biases}
Pretrained language models and Large Language Models (LLMs)~\cite{devlin2019bert,liu2019roberta,chen2024bge,brown2020language,dubey2024llama} provide rich semantic priors for zero-shot educational tasks. In cognitive diagnosis, recent efforts fall into three streams: in-context prompting that treats LLMs as direct evaluators~\cite{ma2025llmszero}, textual profiling (\textit{e.g.}, LRCD~\cite{LRCD}, KCD~\cite{KCD}) that summarizes student and exercise statuses into natural language descriptions, and token-level fusion (\textit{e.g.}, LMCD~\cite{LMCD}) that concatenates student tokens with exercise text in hidden states. Despite their effectiveness, we formalize that these approaches suffer from the \textit{Language-Centric Cognitive Fallacy}: treating psychometric diagnosis as a text-matching task. On the student side, textual profiling causes \textit{textual compression of cognitive evidence}, collapsing fine-grained continuous proficiencies into coarse summaries. On the exercise side, semantic embeddings introduce \textit{surface-similarity bias}~\cite{mccoy2019right,geirhos2020shortcut,niven2019probing}, where models are misled by superficial narrative contexts rather than underlying mathematical structures. Although contrastive learning has been introduced to align representations in visual and NLP domains~\cite{oord2018representation,chen2020simple,khosla2020supervised}, naive text-level alignment fails to separate cover stories from operational mechanisms. MACR addresses this by projecting semantics into measurement variables recalibrated via dual-space (measurement and behavior) contrastive objectives.

\subsection{Test Reliability and LLM Uncertainty Quantification}
Zero-shot LLM inferences are notoriously vulnerable to phrasing variations and prompt formatting~\cite{wei2022chain}. Although consistency sampling, self-paraphrasing and consensus strategies~\cite{wang2022self,chen2023universal,chen2024self_para} help quantify prediction uncertainty in NLP, educational measurement has long evaluated test stability through \textit{parallel-form reliability} in Classical Test Theory (CTT)~\cite{cronbach1951coefficient,haertel2006reliability,lord1980applications}, which posits that equivalent test forms should produce consistent true-score measurements. Existing uncertainty-aware CDMs focus almost exclusively on noisy response logs or uncertain student proficiencies~\cite{li2024relicd,kendall2017uncertainties,guo2017calibration}, neglecting the wording-induced instability of LLM-encoded cold-start items. MACR bridges test-theoretic parallel forms with zero-shot inference, utilizing an unsupervised consensus-weighting scheme over isomorphic variants to suppress phrasing outliers.

\begin{figure*}[t]
    \centering
    \includegraphics[width=\textwidth]{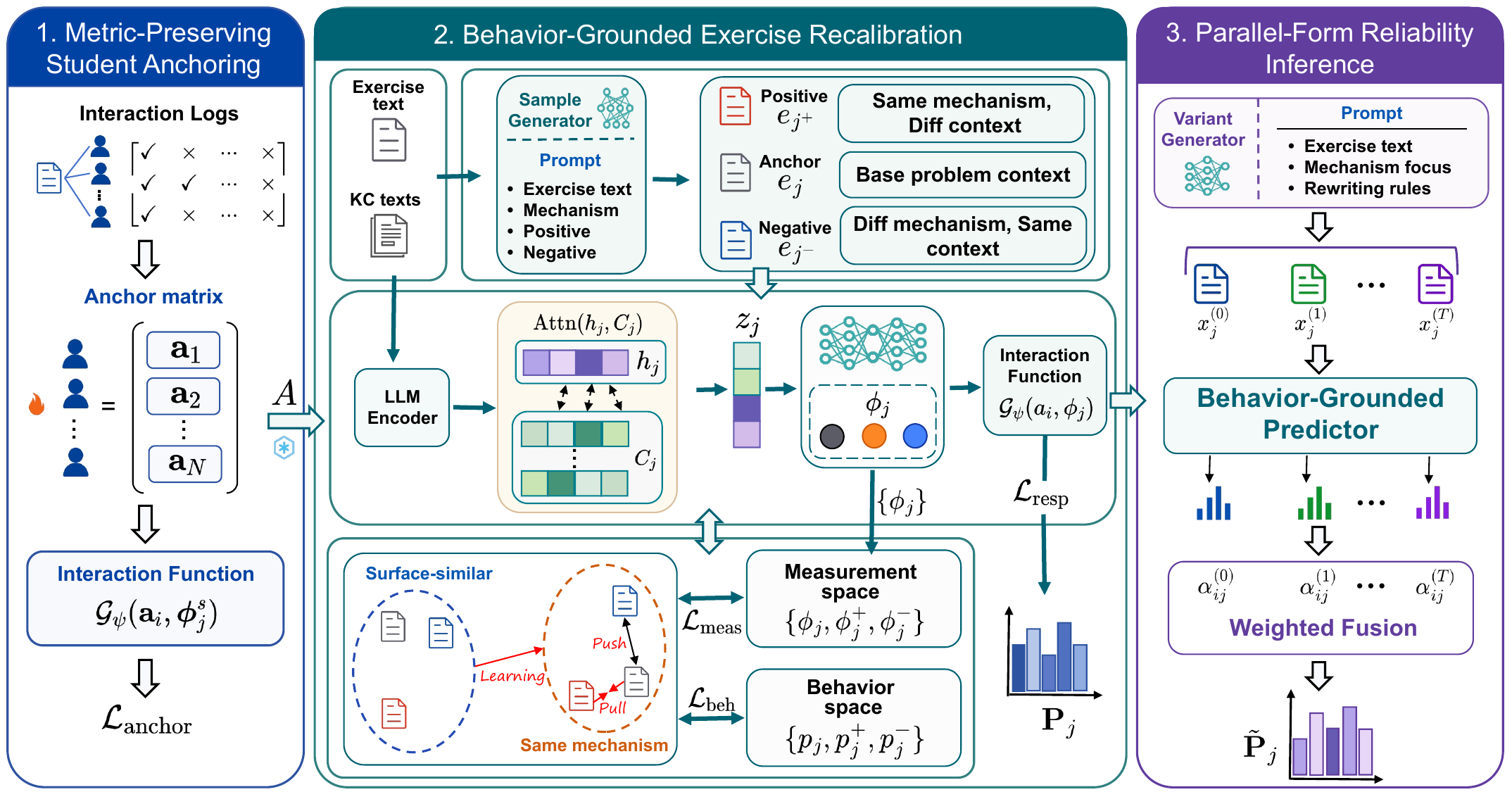}
    \caption{Overview of the MACR framework. The framework comprises three stages: Metric-Preserving Student Anchoring from historical responses, Behavior-Grounded Exercise Recalibration via semantic-to-measurement projection, and Parallel-Form Reliability Inference across semantically equivalent variants.}
    \label{figs:framework}
\end{figure*}

\section{Problem Formulation}
\label{sec:problem}
\subsection{Zero-Shot Exercise Cold-Start Formulation}
Let $\mathcal{U}=\{u_1,u_2,\dots,u_N\}$ denote the set of students, $\mathcal{K}=\{c_1,c_2,\dots,c_K\}$ denote the set of knowledge concepts (KC), and $\mathcal{E}=\mathcal{E}^s\cup\mathcal{E}^t$ denote the set of exercises, where $\mathcal{E}^s$ and $\mathcal{E}^t$ are disjoint set of source and target exercise ($\mathcal{E}^s\cap\mathcal{E}^t=\emptyset$). Each exercise $e_j\in\mathcal{E}$ is accompanied by a textual stem $x_j$ and an annotated subset of KC $\mathcal{K}_j\subseteq\mathcal{K}$. The observed source-domain interaction logs are denoted as $\Omega^s=\{(u_i,e_j,y_{ij}) \mid u_i\in \mathcal{U}, e_j\in\mathcal{E}^s, y_{ij}\in\{0,1\}\}$, where $y_{ij}=1$ indicates that the student $u_i$ answers the exercise $e_j$ correctly and $y_{ij}=0$ otherwise. We focus on the \emph{cold start exercise} setting for the zero-shot cognitive diagnosis. In this setting, the target exercises $e_j\in\mathcal{E}^t$ arrive without historical student responses during training, while sharing overlapping knowledge concepts with the source domain ($\mathcal{K}^s\cap\mathcal{K}^t\neq\emptyset$, where $\mathcal{K}^s=\bigcup_{e_m\in\mathcal{E}^s}\mathcal{K}_m$ and $\mathcal{K}^t=\bigcup_{e_j\in\mathcal{E}^t}\mathcal{K}_j$). Formally, given the source response logs $\Omega^s$ and the side information $(x_j, \mathcal{K}_j)$ of an unseen target exercise $e_j\in\mathcal{E}^t$, the goal is to induce the probability distribution of the student response $\mathbf{p}_j=[p_{1j},p_{2j},\dots,p_{Nj}]\in[0,1]^N$, where $p_{ij}=P(y_{ij}=1\mid u_i,e_j)$.

\subsection{Operational Definition of Cognitive Mechanism}
A central premise of our framework is distinguishing an exercise's superficial text from its underlying \emph{cognitive mechanism}. Since cognitive reasoning can be viewed at varying levels of abstraction, we operationally anchor the granularity of the cognitive mechanism of an exercise to the KC space of the diagnostic system $\mathcal{K}$ and its required problem-solving structure. Specifically, the cognitive mechanism of an exercise $e_j$ is defined by the tuple $(\mathcal{K}_j, \mathcal{O}_j)$, where $\mathcal{K}_j$ specifies the targeted knowledge concepts and $\mathcal{O}_j$ denotes the underlying operational reasoning structure (\textit{i.e.}, the governing mathematical rules, relational constraints, and multi-step inference logic required to reach the solution), independent of its narrative cover story. Under this operational definition:
\begin{itemize}
    \item \textbf{Mechanism-Equivalent Exercises:} Two exercises $e_j$ and $e_{j^+}$ are \emph{mechanism-equivalent} if they share the same target KC set ($\mathcal{K}_j = \mathcal{K}_{j^+}$) and an isomorphic operational reasoning structure ($\mathcal{O}_j \cong \mathcal{O}_{j^+}$), even if their surface narratives $x_j$ and $x_{j^+}$ come from completely different real-world scenarios (\textit{e.g.}, reframing a linear rate equation from ``vehicle travel'' to ``factory production''). Psychometrically, mechanism-equivalent exercises impose consistent proficiency demands and difficulty thresholds, thereby inducing aligned response distributions across the student population.
    \item \textbf{Surface-Similar but Mechanism-Different Exercises:} Two exercises $e_j$ and $e_{j^-}$ are \emph{surface similar but mechanism-different} if their textual stems $x_j$ and $x_{j^-}$ share high lexical overlap or identical background scenarios, but differ in either their assessed KCs ($\mathcal{K}_j \neq \mathcal{K}_{j^-}$) or their operational reasoning structures ($\mathcal{O}_j \not\cong \mathcal{O}_{j^-}$, \textit{e.g.}, a first-order linear relation versus a quadratic relation under the same ``vehicle travel'' cover story), thus requiring distinct student proficiency profiles to solve.
\end{itemize}

\section{Mechanism-Aware Cognitive Recalibration}

To alleviate the Language-Centric Cognitive Fallacy under zero-shot scenarios, we propose our MACR, a framework that converts LLM-derived semantic priors into behavior-based diagnostic variables through a three-stage pipeline, as illustrated in Fig.~\ref{figs:framework}. First, \textbf{on the student side}, MACR exploits the metric-preserving student anchoring to learn continuous student anchors from source-domain responses, preserving student-side cognitive evidence without textualizing historical interactions. Second, \textbf{on the exercise side}, with frozen anchors, MACR deploys the behavior-grounded exercise recalibration module to project the exercise and KC semantics into measurement variables. Measurement and behavior-level contrastive objectives further recalibrate the exercise space to separate surface similarity from cognitive-mechanism equivalence. Third, \textbf{during inference}, MACR performs parallel-form reliability inference to produce stable results via constructing semantically equivalent variants, estimating prediction consistency across them and down-weighting unreliable predictions. The overall training and inference procedure is summarized in Algorithm~\ref{alg:macr}.

\begin{algorithm}[t]
\caption{MACR Training and Inference}
\label{alg:macr}
\begin{algorithmic}[1]
\REQUIRE Source responses $\Omega^s$, exercise texts $\{x_j\}$, KC sets $\{\mathcal{K}_j\}$, contrastive sets $\{\mathcal{P}(j), \mathcal{N}(j)\}$, interaction function $\mathcal{G}_{\psi}$
\ENSURE Zero-shot response predictions $\{\tilde{p}_{ij}\}$ for target exercises $e_j \in \mathcal{E}^t$
\STATE \textbf{Stage 1: Metric-Preserving Student Anchoring}
\FOR{each epoch}
    \STATE Sample mini-batch $\mathcal{B} \subset \Omega^s$; compute $\hat{y}_{ij}^s = \mathcal{G}_{\psi}(\mathbf{a}_i, \phi_j^s)$ via Eq.~\eqref{eq:interaction}
    \STATE Update student anchors $\mathbf{A}$, source variables $\{\phi_j^s\}$, and $\psi$ via $\mathcal{L}_{\text{anchor}}$ in Eq.~\eqref{eq:anchor_loss}
\ENDFOR
\STATE \textbf{Freeze} $\mathbf{A}$ and $\psi$; discard temporary source parameters $\{\phi_j^s\}$
\STATE \textbf{Stage 2: Behavior-Grounded Exercise Recalibration}
\FOR{each epoch}
    \STATE For anchor $e_j$ and its contrastive pairs $\mathcal{P}(j) \cup \mathcal{N}(j)$, extract LLM features $(h_j, C_j)$ and fuse $z_j$ via Eq.~\eqref{eq:kc_attn}
    \STATE Project $z_j$ to measurement variables $\phi_j$ via Eq.~\eqref{eq:measurement_projection} and induce $p_{ij} = \mathcal{G}_{\psi}(\mathbf{a}_i, \phi_j)$ over frozen $\mathbf{A}$ via Eq.~\eqref{eq5}
    \STATE Compute $\mathcal{L}_{\text{sim}} = \mathcal{L}_{\text{resp}} + \lambda_m \mathcal{L}_{\text{meas}} + \lambda_b \mathcal{L}_{\text{beh}}$ via Eqs.~\eqref{eq:resp_loss}--\eqref{eq:sim_loss}
    \STATE Update predictor parameters $\Theta_{\text{pred}} = \{\theta_{\text{LoRA}}, \theta_{\text{attn}}, \{\theta_q\}\}$ via $\mathcal{L}_{\text{sim}}$
\ENDFOR
\STATE \textbf{Freeze} predictor parameters $\Theta_{\text{pred}}$
\STATE \textbf{Stage 3: Parallel-Form Reliability Inference}
\FOR{each target exercise $e_j \in \mathcal{E}^t$}
    \STATE Generate $T$ variants to form $\mathcal{V}_j = \{x_j^{(t)}\}_{t=0}^T$ via Eq.~\eqref{eq:variant_pool}; compute $\phi_j^{(t)}$ and $p_{ij}^{(t)} = \mathcal{G}_{\psi}(\mathbf{a}_i, \phi_j^{(t)})$ via Eq.~\eqref{eq:variant_pred}
    \STATE Compute consensus $\mu_{ij}$, reliability weights $\alpha_{ij}^{(t)}$, and final prediction $\tilde{p}_{ij} = \sum_{t=0}^T \alpha_{ij}^{(t)} p_{ij}^{(t)}$ via Eq.~\eqref{eq:reliability_weight}
\ENDFOR
\end{algorithmic}
\end{algorithm}

\subsection{Metric-Preserving Student Anchoring}

In zero-shot cognitive diagnosis, target exercises lack response records, whereas source-domain student interactions are typically available. To this end, MACR first constructs a student-side metric coordinate system before handling unseen exercises. This design follows the psychometric view that student proficiency is a latent continuous variable inferred from behavioral responses~\cite{rasch1960probabilistic,lord1980applications,reckase2009multidimensional}. It directly addresses the \emph{Textual Compression of Cognitive Evidence}: converting historical interactions into textual profiles compresses fine-grained proficiency differences into coarse semantic descriptions, which limits personalized diagnosis.

To preserve student-side behavioral evidence, MACR learns non-linguistic continuous student anchors from source-domain interactions instead of relying on textual summaries. For each student $u_i$, we denote the proficiency anchor as $\mathbf{a}_i \in \mathbb{R}^d$ and collect all anchors as $\mathbf{A}=[\mathbf{a}_1;\cdots;\mathbf{a}_N]\in\mathbb{R}^{N\times d}$, where $d$ is the latent cognitive dimension (aligned with the KC space $|\mathcal{K}|$ or a compact latent subspace). We optimize these anchors alongside source-domain exercise parameters through response reconstruction using binary cross-entropy (BCE) loss:
\begin{equation}
\mathcal{L}_{\text{anchor}} = \frac{1}{|\Omega^s|}\sum_{(i,j)\in\Omega^s}\mathrm{BCE}\!\left(y_{ij},\hat{y}_{ij}^s\right),
\label{eq:anchor_loss}
\end{equation}
where the source-domain response probability is modeled via a psychometric interaction function $\mathcal{G}_{\psi}$:
\begin{equation}
\hat{y}_{ij}^s = \mathcal{G}_{\psi}\!\left(\mathbf{a}_i, \phi_j^s\right).
\label{eq:interaction}
\end{equation}
Here, $\mathcal{G}_{\psi}$ is the shared diagnostic interaction function used across all stages, and $\phi_j^s = \{\mathbf{r}_j^s, \mathbf{b}_j^s, s_j^s\}$ denotes the exercise-side measurement variables of source exercise $e_j$, comprising a non-negative knowledge-demand vector $\mathbf{r}_j^s \in \mathbb{R}_+^d$ (masked by the exercise's KC indicator $\mathcal{K}_j$), a difficulty-threshold vector $\mathbf{b}_j^s \in \mathbb{R}^d$, and a positive discrimination scalar $s_j^s \in \mathbb{R}_+$. To evaluate compatibility across linear and nonlinear diagnostic assumptions, we instantiate $\mathcal{G}_{\psi}$ with two canonical backbones:
\begin{itemize}
    \item \textbf{MIRT Instantiation:} Under Multidimensional Item Response Theory~\cite{reckase2009multidimensional}, $\mathcal{G}_{\psi}$ is parameter-free ($\psi=\emptyset$) and models the response probability via a bilinear logistic formulation: $\mathcal{G}_{\text{MIRT}}(\mathbf{a}_i, \phi_j) = \sigma\!\left(s_j \cdot (\mathbf{r}_j)^\top (\mathbf{a}_i - \mathbf{b}_j)\right)$, where $\sigma(\cdot)$ denotes the sigmoid function.
    \item \textbf{NCD Instantiation:} Following NeuralCD~\cite{ncd_ref}, we first compute the diagnostic interaction vector $\mathbf{x}_{ij} = \mathbf{r}_j \odot \left(\sigma(\mathbf{a}_i) - \sigma(\mathbf{b}_j)\right) \cdot \sigma(s_j)$, where $\odot$ is the Hadamard product, and pass $\mathbf{x}_{ij}$ through a monotonic multi-layer perceptron $\mathcal{G}_{\text{NCD}}(\mathbf{a}_i, \phi_j) = f_{\psi}(\mathbf{x}_{ij})$. Crucially, to enforce the psychometric \emph{monotonicity assumption} ($\frac{\partial \mathcal{G}_{\text{NCD}}}{\partial a_{ik}} \ge 0$ for every cognitive dimension $k$), all weight matrices in $f_{\psi}$ are parameterized via non-negative transformations ($\mathrm{Softplus}$) with monotonic activations.
\end{itemize}

Crucially, the strict monotonicity constraint of $\mathcal{G}_{\psi}$ prevents the student anchor matrix $\mathbf{A}$ from degenerating into arbitrary identity embeddings: because response probabilities are monotonically governed by the coordinate differences $(\mathbf{a}_i - \mathbf{b}_j)$, minimizing $\mathcal{L}_{\text{anchor}}$ embeds students into an ordinal metric coordinate system where geometric proximity reflects behavioral response similarity. After Stage~1 converges, both $\mathbf{A}$ and the monotonic interaction parameters $\psi$ are frozen, serving as a fixed behavioral coordinate system for evaluating unseen cold-start exercises.

\subsection{Behavior-Grounded Exercise Recalibration}

With the student coordinate system fixed, this section addresses how to incorporate cold-start exercises into that space. The goal is to produce measurement variables for each unseen exercise, so that they could yield diagnostically meaningful response predictions when evaluated against the frozen anchors. Specifically, we project each exercise's text and KC semantics into the measurement variables required by $\mathcal{G}_{\psi}$, so that LLM-derived representations are expressed in a form compatible with the diagnostic model. Then, we evaluate these projected variables against source-domain responses using the shared interaction function, ensuring that the mapping is grounded in actual student behavior. Further, we apply contrastive objectives at both the measurement and behavior levels, so that the resulting space reflects cognitive mechanisms rather than surface similarities.

\subsubsection{From semantic priors to measurement variables}
Given an exercise $e_j$ with textual stem $x_j$ and associated KCs $\mathcal{K}_j$, MACR obtains the LLM-derived exercise representation $h_j = f_{\mathrm{LLM}}(x_j) \in \mathbb{R}^{d_h}$ and KC representations $C_j = [c_k]_{k \in \mathcal{K}_j} \in \mathbb{R}^{|\mathcal{K}_j| \times d_h}$ with $c_k = f_{\text{LLM}}(t_k) \in \mathbb{R}^{d_h}$, where $t_k$ denotes the textual description of KC $k$ and $d_h$ is the hidden dimension of the LLM encoder. This use of pretrained language representations is related to prior text encoders and embedding models~\cite{devlin2019bert,liu2019roberta,reimers2019sentence,chen2024bge}. 
To align the exercise semantics with its intended cognitive targets, we treat the exercise representation $h_j$ as the query to attend over its associated KC representations $C_j$ via scaled dot-product attention~\cite{vaswani2017attention}, and concatenate the aggregated KC context $\tilde{c}_j$ with $h_j$ to form $z_j \in \mathbb{R}^{2d_h}$:
\begin{equation}
\label{eq:kc_attn}
\begin{gathered}
\tilde{c}_j = \sum_{k \in \mathcal{K}_j} \mathrm{softmax}_k\!\left(\frac{(W_Q h_j)^\top (W_K c_k)}{\sqrt{d_h}}\right) W_V c_k, \\
z_j = [h_j; \tilde{c}_j],
\end{gathered}
\end{equation}
where $W_Q, W_K, W_V \in \mathbb{R}^{d_h \times d_h}$ are learnable linear projection matrices.

Since $z_j$ is still derived from the language space, MACR does not use it as the final diagnostic feature. Instead, it is passed through a measurement-variable bottleneck. 
Specifically, for each measurement variable $q \in \mathcal{T}_{\psi} = \{r, b, s\}$, MACR employs a dedicated two-layer MLP projection head $g_{\theta_q}(z_j) = W_2^{(q)} \mathrm{GELU}(W_1^{(q)} z_j + b_1^{(q)}) + b_2^{(q)}$ (where $W_1^{(q)} \in \mathbb{R}^{d_m \times 2d_h}$ compresses the fused semantics into a $d_m$-dimensional hidden layer, followed by $W_2^{(q)}$ mapping to the target cognitive dimension $d$ or scalar $1$). To satisfy the psychometric domain constraints of $\mathcal{G}_{\psi}$, the exercise-side measurement variables $\phi_j = \{\mathbf{r}_j, \mathbf{b}_j, s_j\}$ are parameterized as:
\begin{equation}
\label{eq:measurement_projection}
\begin{gathered}
\mathbf{r}_j = \mathbf{q}_j \odot \sigma\!\left(g_{\theta_r}(z_j)\right), \quad \mathbf{b}_j = g_{\theta_b}(z_j), \\
s_j = \mathrm{Softplus}\!\left(g_{\theta_s}(z_j)\right),
\end{gathered}
\end{equation}
where $\mathbf{q}_j \in \{0,1\}^d$ is the binary KC indicator mask of $\mathcal{K}_j$, ensuring that the knowledge demand $\mathbf{r}_j \in \mathbb{R}_+^d$, difficulty threshold $\mathbf{b}_j \in \mathbb{R}^d$, and discrimination sensitivity $s_j \in \mathbb{R}_+$ strictly match the coordinate space of Stage~1.

\subsubsection{From measurement variables to response distributions}
An exercise representation is diagnostically meaningful only when it induces plausible response behavior over anchored students. Therefore, MACR evaluates the projected measurement variables through the same interaction function used in the metric-preserving student anchoring stage:
\begin{equation}
p_{ij}=\mathcal{G}_{\psi}(\mathbf{a}_i,\phi_j).
\label{eq5}
\end{equation}
Evaluating all student anchors in parallel yields the student-wise response distribution $\mathbf{p}_j=[p_{1j},\ldots,p_{Nj}]\in[0,1]^N$. 
During training, the same semantic-to-measurement pipeline (referred to as the Behavior-Grounded Predictor in Fig.~\ref{figs:framework}) is applied to source-domain exercises and optimized by reconstructing observed source responses:
\begin{equation}
\label{eq:resp_loss}
\mathcal{L}_{\mathrm{resp}} =
\frac{1}{|\Omega^s|}
\sum_{(i,j)\in\Omega^s}
\mathrm{BCE}(y_{ij},p_{ij}).
\end{equation}
This objective grounds exercise-side measurement variables in actual student response behavior, while allowing the learned mapping to be applied to unseen cold-start exercises during inference.

\subsubsection{Mechanism-driven contrastive recalibration}

Although $\mathcal{L}_{\text{resp}}$ provides behavioral supervision, it does not explicitly remove the surface-similarity bias inherited from LLM semantic priors. Grounded in our operational definition of cognitive mechanism $(\mathcal{K}_j, \mathcal{O}_j)$ in Section~\ref{sec:problem}, MACR constructs a positive index set $\mathcal{P}(j)$ and a hard-negative index set $\mathcal{N}(j)$ for each source anchor exercise $e_j \in \mathcal{E}^s$, where $\mathcal{C}(j) = \mathcal{P}(j) \cup \mathcal{N}(j)$~\cite{oord2018representation,chen2020simple,khosla2020supervised,radford2021learning}. Specifically, each $j^+ \in \mathcal{P}(j)$ indexes a mechanism-equivalent positive exercise $e_{j^+}$ that preserves the target KCs and operational reasoning structure while varying the narrative context, whereas each $j^- \in \mathcal{N}(j)$ indexes a surface-similar hard-negative exercise $e_{j^-}$ that retains the background scenario of $x_j$ but alters the underlying mathematical operations or target KCs. To mitigate potential generation noise, the constructed triplets undergo consistency filtering and quality verification to remove invalid or ambiguous samples prior to training.

At the measurement level, mechanism-equivalent exercises should induce similar measurement variables. Let $\mathbf{m}_j$ denote the normalized concatenation of all variables in measurement-variable set $\phi_j$, and define $\kappa_m(j, j') = \exp(\mathrm{sim}(\mathbf{m}_j, \mathbf{m}_{j'}) / \tau_m)$ with $\tau_m$ as the temperature parameter. The measurement-level contrastive loss is
\begin{equation}
\label{eq:meas_loss}
\mathcal{L}_{\text{meas}} = -\sum_{j} \log \frac{\sum_{j^+ \in \mathcal{P}(j)} \kappa_m(j, j^+)}{\sum_{j' \in \mathcal{C}(j)} \kappa_m(j, j')}.
\end{equation}
At the behavior level, mechanism-equivalent exercises should also induce similar response distributions over anchored students. Using the predicted probabilities from Eq.~\eqref{eq5}, we define the behavioral distance over a mini-batch of student anchors $\mathcal{B}_u$ as
\begin{equation}
\label{eq:beh_dist}
D_b(e_j, e_{j'}) = \frac{1}{|\mathcal{B}_u|} \sum_{u_i \in \mathcal{B}_u} \left(p_{ij} - p_{ij'}\right)^2,
\end{equation}
and set $\kappa_b(j, j') = \exp(-D_b(e_j, e_{j'}) / \tau_b)$, with $\tau_b$ as the temperature parameter. Then the behavior-level contrastive loss is
\begin{equation}
\label{eq:beh_loss}
\mathcal{L}_{\text{beh}} = -\sum_{j} \log \frac{\sum_{j^+ \in \mathcal{P}(j)} \kappa_b(j, j^+)}{\sum_{j' \in \mathcal{C}(j)} \kappa_b(j, j')}.
\end{equation}
The overall objective for exercise-side simulation and recalibration is
\begin{equation}
\label{eq:sim_loss}
\mathcal{L}_{\text{sim}} = \mathcal{L}_{\text{resp}} + \lambda_m \mathcal{L}_{\text{meas}} + \lambda_b \mathcal{L}_{\text{beh}},
\end{equation}
where $\lambda_m$ and $\lambda_b$ control the strengths of measurement-level and behavior-level recalibration. After recalibration, exercise representations are no longer judged by language similarity alone, but by the measurement variables and student-wise response distributions they induce.

\subsection{Parallel-Form Reliability Inference}

Although mechanism-driven recalibration mitigates surface-similarity bias, zero-shot inference can still be sensitive to the specific wording of a cold-start exercise. A single phrasing may induce unstable predictions for certain students, especially when the exercise text deviates from the semantic patterns seen during training. Therefore, the question is whether the induced student--exercise prediction is reliable under mechanism-equivalent reformulations.

Inspired by the parallel-form reliability principle in Classical Test Theory~\cite{lord1980applications,haertel2006reliability}, MACR performs reliability-aware inference over multiple equivalent exercise forms. For each cold-start exercise $e_j$, we construct the aggregation pool $\mathcal{V}_j$ comprising the original phrasing and $T$ mechanism-equivalent but semantically diverse variants generated by mechanism-preserving prompts:
\begin{equation}
\label{eq:variant_pool}
\mathcal{V}_j=\{x_j^{(0)},x_j^{(1)},\dots,x_j^{(T)}\},
\end{equation}
where $x_j^{(0)}\equiv x_j$ denotes the original exercise stem and $x_j^{(1)},\dots,x_j^{(T)}$ denote the generated variants. Including the original phrasing is essential because it is the only form guaranteed to be faithful to the actual exercise at cold-start time; incorporating it into the aggregation avoids discarding the ground-truth wording. The pool thus contains $T{+}1$ forms.
We adopt a Chain-of-Thought (CoT) prompting strategy with three variant templates, as shown in Table~\ref{tab:prompts}: \emph{Heuristic} injects step-by-step reasoning cues; \emph{Logic Distillation} strips narrative context into bare-bones mathematical logic; \emph{Isomorphic} replaces the surface scenario while preserving numbers, operations, and underlying KCs. All templates enforce strict preservation of the mathematical mechanism, difficulty, and ground-truth answer.
These three templates define complementary reformulation dimensions (pedagogical scaffolding, logical abstraction, and scenario transfer); to ensure lexical and contextual diversity across $T$ variants, each variant is generated with explicit non-redundancy constraints and distinct target scenarios.

\begin{table}[t]
\centering
\caption{Prompt templates for generating parallel-form variants.}
\label{tab:prompts}
\renewcommand{\arraystretch}{1.3}
\resizebox{\columnwidth}{!}{
\begin{tabular}{p{0.95\linewidth}}
\toprule
\textbf{System Prompt:} You are an expert educational psychologist and math teacher. Your task is to rewrite the given exercise into a specific variant while strictly maintaining its mathematical mechanism, difficulty, and ground-truth answer. \\
\midrule
\textbf{[Heuristic Variant Prompt]:} Rewrite the following exercise by injecting detailed, step-by-step reasoning cues and hints into the narrative. Make it feel like a teacher is guiding the student. \\
\textbf{[Logic Distillation Variant Prompt]:} Strip away all narrative background and real-world context from the following exercise. Condense it into bare-bones mathematical logic and explicit formulaic requirements. \\
\textbf{[Isomorphic Variant Prompt]:} Completely change the surface narrative and real-world scenario of the following exercise (\textit{e.g.}, change ``shopping'' to ``factory production'') without altering the numbers, operations, or the underlying knowledge concepts being tested. \\
\bottomrule
\end{tabular}
}
\end{table}

Each form in $\mathcal{V}_j$ is processed by the same behavior-grounded predictor to obtain its measurement variables $\phi_j^{(t)}$. 
The prediction for student $u_i$ under the $t$-th variant is then computed through the shared interaction function:
\begin{equation}
\label{eq:variant_pred}
p_{ij}^{(t)} = \mathcal{G}_{\psi}(\mathbf{a}_i,\phi_j^{(t)}), \qquad t=0,\dots,T.
\end{equation}

Since target responses are unavailable in the zero-shot setting, MACR cannot directly assess the reliability of each prediction by comparing it with ground-truth labels. We therefore use cross-form behavioral consistency as a proxy: if different mechanism-equivalent forms induce similar predictions for the same student--exercise pair, the prediction is more likely to be driven by the underlying cognitive mechanism rather than by accidental wording. Specifically, for each student--exercise pair $(u_i,e_j)$, we compute the cross-form consensus as $\mu_{ij}=\frac{1}{T+1}\sum_{t=0}^{T}p_{ij}^{(t)}$.
Then MACR assigns larger weights to forms that are closer to the consensus rather than uniformly averaging all forms. Let $d_{ij}^{(t)}=(p_{ij}^{(t)}-\mu_{ij})^2$ denote the deviation of the $t$-th form, the reliability weight and final prediction are computed as
\begin{equation}
\label{eq:reliability_weight}
\alpha_{ij}^{(t)} =
\frac{\exp(-d_{ij}^{(t)}/\tau_u)}
{\sum_{\ell=0}^{T}\exp(-d_{ij}^{(\ell)}/\tau_u)}, 
\quad
\tilde{p}_{ij}=\sum_{t=0}^{T}\alpha_{ij}^{(t)}p_{ij}^{(t)} ,
\end{equation}
where $\tau_u$ controls the sharpness of reliability weighting.

Note that while inspired by classical parallel-form theory, Eq.~\eqref{eq:reliability_weight} estimates unsupervised cross-form prediction centrality~\cite{chen2023universal}; its validity builds upon Stage~2's behavior-grounded recalibration ensuring that the generated variants are mechanism-aligned in expectation, thereby suppressing occasional phrasing-induced outliers rather than amplifying systematic bias.

\section{Experiments}
\label{sec:experiments}
\subsection{Experimental Setup}
\label{subsec:setup}

\subsubsection{Datasets and Preprocessing}
We conduct experiments on NIPS34 and XES3G5M, both of which provide exercise texts, knowledge-concept annotations, and student--exercise response records. For both datasets, we applied preprocessing steps to ensure data quality: exercises with missing KC tags were filtered out; for XES3G5M, fine-grained KC trees were unified into a flattened 1,175-dimensional KC space; students with fewer than 15 interaction logs and exercises with fewer than 10 source-domain responses were removed to prevent sparsity during student anchoring; all mathematical formulas were normalized into standard LaTeX format, and images or unrecognizable characters were replaced with textual placeholders. For each of five independent exercise-level splits, 20\% of exercises were held out as the zero-shot target set, and the remaining source exercises were divided into training and pseudo-cold validation sets at a 9:1 ratio. Hyperparameters are selected exclusively using the pseudo-cold validation exercises; target responses are used only for final evaluation. Table~\ref{table:dataSet} summarizes the statistics of the processed datasets.

\subsubsection{Compared Methods} 
We compare MACR with the following categories of baselines, all applicable to MIRT/NCDM prediction heads.

\textbf{Reference Bounds:} \textbf{Random} samples response probabilities from $\mathrm{Uniform}(0,1)$ and serves as a lower bound. \textbf{Oracle} splits the target cold-start exercises into 80\% training and 20\% test subsets, trains the CDM directly on the 80\% portion, and evaluates on the remaining 20\%, following the protocol of~\cite{LMCD}. This baseline represents the supervised performance of fitting isolated item parameters under the \emph{same} interaction function when target responses are partially observed; it serves as a reference for each CDM backbone rather than a strict theoretical upper bound, since cross-exercise semantic regularization and multi-form ensemble inference may exceed isolated parameter fitting.

\textbf{TechCD:} a graph-based method that propagates cognitive signals across exercises through exercise--KC relational structures~\cite{gao2023techcd}.

\textbf{NLP-based:} pretrained language baselines, including \textbf{BERT}, \textbf{RoBERTa}, and \textbf{BGE}~\cite{devlin2019bert,liu2019roberta,chen2024bge}, which encode exercise text and KC descriptions as semantic priors for cold-start initialization.

\textbf{KCD:} a framework that utilizes LLMs to generate textual diagnostic summaries of students and exercises, aligning them via contrastive learning~\cite{KCD}.

\textbf{LMCD:} a state-of-the-art zero-shot framework that utilizes LLMs to enrich textual descriptions via knowledge diffusion and concatenates student tokens with exercise texts to capture interactions via causal attention~\cite{LMCD}.

\textbf{Direct-LLM:} a training-free in-context prompting baseline that directly feeds a student's historical interaction logs alongside the unseen target exercise stem and KC descriptions into the backbone LLM (Qwen2.5-72B-Instruct) as a direct diagnostician, where continuous correctness probabilities are derived from the normalized next-token logits of ``Yes'' and ``No''.

\subsubsection{Evaluation Metrics} Following standard practice in cognitive diagnosis, we adopt AUC, prediction accuracy (ACC), and root mean square error (RMSE) as the main evaluation metrics. All results are reported as mean $\pm$ standard deviation over five independent exercise-level splits.

\begin{table}[t]
\centering
\caption{Statistics of the processed XES3G5M and NIPS34 datasets.}
\label{table:dataSet}
\small
\renewcommand{\arraystretch}{1.15}
\setlength{\tabcolsep}{3pt}
\begin{tabular*}{\columnwidth}
{@{\extracolsep{\fill}}lrr@{}}
\toprule
\textbf{Metric} & \textbf{XES3G5M} & \textbf{NIPS34} \\
\midrule
\rowcolor[gray]{0.95}
\multicolumn{3}{l}{\textit{Scale Information}} \\
\# Students  & 11,453    & 4,918     \\
\# Exercises & 7,652     & 948       \\
\# KCs       & 1,175     & 86        \\
\# Logs      & 5,139,044 & 1,382,727 \\
\midrule
\rowcolor[gray]{0.95}
\multicolumn{3}{l}{\textit{Interaction Statistics}} \\
Logs per Student         & 448.7   & 281.2 \\
Logs per Exercise        & 671.6   & 1,458.6 \\
Interaction Density (\%) & 5.86    & 29.66 \\
\bottomrule
\end{tabular*}
\end{table}

\begin{table}[t]
\centering
\caption{Hyperparameter Search Space and Optimal Settings Across All Stages.}
\label{tab:hyperparams}
\renewcommand{\arraystretch}{1.12}
\setlength{\tabcolsep}{3pt}
\resizebox{\columnwidth}{!}{%
\begin{tabular}{l|c|c}
\hline
\textbf{Hyperparameter} & \textbf{Search Space} & \textbf{Optimal} \\
\hline
\multicolumn{3}{l}{\emph{\textbf{Stage 1: Metric-Preserving Student Anchoring}}} \\
\hline
Anchor / Latent Dimension ($d$) & $\{64, 128, |\mathcal{K}|\}$ & $|\mathcal{K}|$ \\
Parameter Initialization & $\{\text{Normal}, \text{Xavier Uniform}\}$ & Xavier Uniform \\
Stage 1 Learning Rate & $\{5\text{e-}4, 1\text{e-}3, 2\text{e-}3\}$ & $1\text{e-}3$ \\
Interaction Batch Size ($|\mathcal{B}|$) & $\{512, 1024, 2048\}$ & $1024$ \\
Stage 1 Training Epochs & $\{30, 50, 100\}$ & $50$ \\
\hline
\multicolumn{3}{l}{\emph{\textbf{Stage 2: Behavior-Grounded Exercise Recalibration}}} \\
\hline
LoRA Rank ($r$) & $\{4, 8, 16, 32\}$ & $8$ \\
LoRA Alpha ($\alpha$) & $\{16, 32, 64\}$ & $32$ \\
Stage 2 Learning Rate & $\{5\text{e-}5, 1\text{e-}4, 5\text{e-}4\}$ & $1\text{e-}4$ \\
Student Anchor Batch Size ($|\mathcal{B}_u|$) & $\{64, 128, 256\}$ & $128$ \\
Contrastive Temperatures ($\tau_m, \tau_b$) & $\{0.05, 0.07, 0.1, 0.2\}$ & $0.07, 0.1$ \\
Contrastive Weight ($\lambda_m$) & $\{0.1, 0.5, 1.0\}$ & $0.5$ \\
Contrastive Weight ($\lambda_b$) & $\{0.1, 0.5, 1.0\}$ & $1.0$ \\
Stage 2 Training Epochs & $\{5, 10, 20\}$ & $10$ \\
\hline
\multicolumn{3}{l}{\emph{\textbf{Stage 3: Parallel-Form Reliability Inference}}} \\
\hline
Reliability Temperature ($\tau_u$) & $\{0.05, 0.1, 0.5\}$ & $0.1$ \\
Parallel-Form Variants ($T$) & $\{0, 1, 2, 3, 4, 5, 6\}$ & $2$ \\
\hline
\end{tabular}%
}
\end{table}

\subsubsection{Implementation Details} We use Llama-3.2-3B-Instruct ($d_h=3072$) as the default backbone LLM for semantic prior extraction. To obtain exercise and KC embeddings ($h_j$ and $C_j$ in Stage~2), we format inputs using explicit instruction templates: ``\emph{Analyze the cognitive requirement and mathematical logic of the following exercise: \{stem\}}'' for $x_j$, and ``\emph{Define the educational knowledge concept: \{KC name and description\}}'' for $t_k$, then apply $\ell_2$-normalized last-token pooling over the final hidden states. In Stage~1, student anchors $\mathbf{A}$, source variables $\{\phi_j^s\}$, and interaction parameters $\psi$ are initialized with Xavier uniform initialization and trained for 50 epochs using the AdamW optimizer (weight decay $1\text{e-}4$, learning rate $1\text{e-}3$, batch size $|\mathcal{B}|=1024$). In Stage~2, parameter-efficient adaptation is performed using LoRA ($r=8, \alpha=32$) with MLP hidden dimension $d_m=512$, and optimized via AdamW (learning rate $1\text{e-}4$). Unless otherwise specified, the number of generated variants in Stage~3 is set to $T=2$ (yielding $T+1=3$ parallel forms in total). All models are implemented in PyTorch and trained with DeepSpeed on three NVIDIA RTX 3090 Ti GPUs. Hyperparameters across all stages are selected according to AUC on the pseudo-cold validation exercises. Table~\ref{tab:hyperparams} reports the complete search spaces and optimal settings.

\begin{table*}[t]
\centering
\small
\caption{Overall performance comparison (\%) under the zero-shot exercise cold-start setting. Results are reported as mean $\pm$ standard deviation over five independent exercise-level splits. The best non-oracle result in each block is highlighted in \textbf{bold}. $^*$ indicates statistically significant improvement over the strongest baseline via paired $t$-test ($p < 0.01$).}
\label{tab:overall_performance}
\renewcommand{\arraystretch}{1.15}
\begin{tabularx}{\textwidth}{
@{}
l
l
*{3}{>{\centering\arraybackslash}X}
*{3}{>{\centering\arraybackslash}X}
@{}
}
\toprule
\multirow{2}{*}{\textbf{BASE}}
& \multirow{2}{*}{\textbf{Method}}
& \multicolumn{3}{c}{\textbf{XES3G5M}}
& \multicolumn{3}{c}{\textbf{NIPS34}} \\
\cmidrule(lr){3-5}
\cmidrule(lr){6-8}
& & AUC $\uparrow$
& ACC $\uparrow$
& RMSE $\downarrow$
& AUC $\uparrow$
& ACC $\uparrow$
& RMSE $\downarrow$ \\
\midrule
 & Direct-LLM & 61.85$\pm$0.35 & 70.12$\pm$0.31 & 46.85$\pm$0.18 & 62.42$\pm$0.38 & 58.15$\pm$0.34 & 50.45$\pm$0.21 \\
\midrule
\multirow{9}{*}{MIRT}
& Oracle
& 75.89$\pm$0.33
& 77.82$\pm$0.21
& 39.46$\pm$0.09
& 77.41$\pm$0.22
& 70.76$\pm$0.24
& 43.81$\pm$0.16 \\
& Random
& 49.89$\pm$0.14
& 49.80$\pm$0.22
& 57.75$\pm$0.12
& 49.47$\pm$0.21
& 49.14$\pm$0.26
& 57.60$\pm$0.13 \\
& BERT
& 66.15$\pm$0.32
& 75.83$\pm$0.25
& 41.93$\pm$0.08
& 72.17$\pm$0.24
& 66.38$\pm$0.23
& 46.42$\pm$0.09 \\
& RoBERTa
& 65.78$\pm$0.15
& 76.03$\pm$0.23
& 41.82$\pm$0.09
& 72.04$\pm$0.26
& 66.31$\pm$0.22
& 46.09$\pm$0.11 \\
& BGE
& 67.10$\pm$0.13
& 76.01$\pm$0.12
& 41.82$\pm$0.10
& 73.61$\pm$0.21
& 67.52$\pm$0.24
& 45.81$\pm$0.15 \\
& TechCD
& 52.06$\pm$0.16
& 75.09$\pm$0.21
& 44.48$\pm$0.12
& 55.54$\pm$0.25
& 55.20$\pm$0.23
& 49.69$\pm$0.14 \\
& KCD
& 65.42$\pm$0.12
& 75.38$\pm$0.14
& 42.08$\pm$0.13
& 70.44$\pm$0.21
& 61.46$\pm$0.26
& 48.98$\pm$0.15 \\
& LMCD
& 67.42$\pm$0.21
& 75.59$\pm$0.25
& 41.74$\pm$0.04
& 74.31$\pm$0.23
& 68.23$\pm$0.22
& 45.27$\pm$0.16 \\
& MACR (ours)
& \textbf{68.97$\pm$0.23}\textsuperscript{*}
& \textbf{77.04$\pm$0.29}\textsuperscript{*}
& \textbf{41.03$\pm$0.09}\textsuperscript{*}
& \textbf{75.78$\pm$0.26}\textsuperscript{*}
& \textbf{69.13$\pm$0.19}\textsuperscript{*}
& \textbf{44.64$\pm$0.09}\textsuperscript{*} \\
\midrule
\multirow{9}{*}{NCD}
& Oracle
& 71.66$\pm$0.24
& 76.44$\pm$0.22
& 40.95$\pm$0.16
& 77.11$\pm$0.23
& 70.68$\pm$0.21
& 44.18$\pm$0.15 \\
& Random
& 50.68$\pm$0.25
& 50.13$\pm$0.21
& 57.63$\pm$0.12
& 50.11$\pm$0.24
& 50.16$\pm$0.16
& 57.45$\pm$0.13 \\
& BERT
& 62.71$\pm$0.21
& 72.20$\pm$0.16
& 44.70$\pm$0.13
& 71.59$\pm$0.22
& 66.53$\pm$0.25
& 47.07$\pm$0.14 \\
& RoBERTa
& 62.24$\pm$0.23
& 71.00$\pm$0.24
& 46.22$\pm$0.15
& 72.04$\pm$0.31
& 66.30$\pm$0.22
& 46.10$\pm$0.16 \\
& BGE
& 62.61$\pm$0.24
& 72.46$\pm$0.22
& 44.78$\pm$0.11
& 73.39$\pm$0.26
& 67.41$\pm$0.25
& 45.98$\pm$0.13 \\
& TechCD
& 55.45$\pm$0.15
& 75.01$\pm$0.23
& 43.27$\pm$0.09
& 55.75$\pm$0.22
& 54.14$\pm$0.24
& 52.80$\pm$0.11 \\
& KCD
& 67.41$\pm$0.22
& 76.02$\pm$0.15
& 41.62$\pm$0.13
& 72.09$\pm$0.26
& 66.07$\pm$0.21
& 48.19$\pm$0.14 \\
& LMCD
& 64.08$\pm$0.16
& 74.36$\pm$0.21
& 42.84$\pm$0.12
& 74.27$\pm$0.24
& 67.76$\pm$0.25
& 45.45$\pm$0.13 \\
& MACR (ours)
& \textbf{67.77$\pm$0.26}\textsuperscript{*}
& \textbf{76.34$\pm$0.23}\textsuperscript{*}
& \textbf{41.53$\pm$0.09}\textsuperscript{*}
& \textbf{75.82$\pm$0.31}\textsuperscript{*}
& \textbf{69.06$\pm$0.28}\textsuperscript{*}
& \textbf{44.72$\pm$0.07}\textsuperscript{*} \\
\bottomrule
\end{tabularx}
\vspace{-5pt}
\end{table*}

\subsection{Performance Comparisons}
To verify the effectiveness of MACR, Table~\ref{tab:overall_performance} reports the diagnostic performance comparisons of various methods under the zero-shot exercise cold-start setting. Two representative interaction functions, MIRT and NCD, are adopted to assess compatibility across different educational measurement assumptions. Overall, MACR consistently and significantly ($p < 0.01$ via paired $t$-tests) achieves the best performance among all non-oracle methods across both datasets, both interaction functions, and all three evaluation metrics, substantially narrowing the gap toward the supervised Oracle reference.

Comparing different baseline categories reveals several clear trends. First, directly prompting an LLM with historical interaction records (Direct-LLM) yields the weakest diagnostic performance among semantic methods ($61.85\%$ and $62.42\%$ AUC on XES3G5M and NIPS34), lagging even behind lightweight encoders like BERT and BGE (we provide a dedicated analysis of its probability miscalibration and context bottlenecks in Section~\ref{Direct-LLM}). Second, the graph-based method TechCD exhibits weak ranking capability in AUC ($52.06\%$ on XES3G5M and $55.54\%$ on NIPS34 under MIRT), because propagating signals solely through exercise--KC topology cannot distinguish fine-grained exercise characteristics when target response logs are absent. Notably, TechCD still attains $\sim 75.0\%$ ACC on XES3G5M despite its near-random AUC; this stems from the dataset's skewed positive class prevalence ($\sim 75.1\%$ overall correctness rate), where simply predicting the majority class yields high thresholded accuracy. Consequently, ranking-based AUC and probability-calibrated RMSE serve as much more discriminative indicators of fine-grained diagnostic quality than ACC on XES3G5M. Third, pretrained language encoders (BERT, RoBERTa, and BGE) substantially outperform TechCD and Direct-LLM by mapping exercise stems and KC descriptions into structured CDM parameters, with BGE generally leading this group. Fourth, LLM-enhanced CDM methods (KCD and LMCD) further leverage richer semantic priors, yet their performance fluctuates across settings. Specifically, KCD underperforms BGE on NIPS34 across both backbones, confirming that compressing student interaction histories into coarse textual summaries loses fine-grained diagnostic evidence. Meanwhile, LMCD performs competitively on NIPS34 but degrades noticeably on XES3G5M under the nonlinear NCD backbone ($64.08\%$ AUC \textit{vs.}\ $67.41\%$ for KCD). By contrast, MACR significantly surpasses the strongest baselines across all configurations ($p < 0.01$). For instance, it outperforms LMCD by $1.55\%$ and $1.47\%$ in AUC under MIRT on XES3G5M and NIPS34, and by $3.69\%$ and $1.55\%$ under NCD (while also consistently exceeding KCD across all metrics). This demonstrates that preserving continuous student anchors and recalibrating exercise semantics into behavior-grounded measurement variables provide stronger diagnostic constraints than direct in-context prompting, language-space alignment, or token-level fusion.

Furthermore, MACR demonstrates strong adaptability across both dataset scales and CDM backbones. On the large-scale, sparse XES3G5M dataset ($5.86\%$ interaction density and $1,175$ KCs) and the denser NIPS34 dataset ($29.66\%$ density and $86$ KCs), MACR consistently maintains top accuracy and lowest RMSE across both linear psychometric (MIRT) and neural (NCD) backbones, confirming its generality as a plug-and-play zero-shot diagnostic framework.

\begin{table*}[t]
\centering
\vspace{-3pt}
\caption{Ablation results of MACR based on NCD.}
\vspace{-3pt}
\label{tab:complete_ablation}
\small
\renewcommand{\arraystretch}{1.15}
\begin{tabularx}{\textwidth}{
@{}
l
*{3}{>{\centering\arraybackslash}X}
*{3}{>{\centering\arraybackslash}X}
@{}
}
\toprule
\multirow{2}{*}{\raisebox{-0.35ex}{\textbf{Variant}}}
& \multicolumn{3}{c}{\textbf{XES3G5M}}
& \multicolumn{3}{c}{\textbf{NIPS34}} \\
\cmidrule(lr){2-4}
\cmidrule(lr){5-7}
& \textbf{AUC}$\uparrow$
& \textbf{ACC}$\uparrow$
& \textbf{RMSE}$\downarrow$
& \textbf{AUC}$\uparrow$
& \textbf{ACC}$\uparrow$
& \textbf{RMSE}$\downarrow$ \\
\midrule
Random Anchor
& 52.86$\pm$0.31
& 52.51$\pm$0.27
& 54.63$\pm$0.14
& 51.08$\pm$0.30
& 54.91$\pm$0.27
& 57.36$\pm$0.16 \\
ACR-Profile Anchor
& 64.94$\pm$0.27
& 74.31$\pm$0.24
& 42.28$\pm$0.11
& 73.31$\pm$0.27
& 66.82$\pm$0.25
& 45.49$\pm$0.13 \\
Text-Profile Anchor
& 64.37$\pm$0.29
& 73.88$\pm$0.26
& 42.61$\pm$0.13
& 72.82$\pm$0.29
& 66.36$\pm$0.26
& 45.83$\pm$0.14 \\
\midrule
w/o KC Attention
& 66.42$\pm$0.26
& 75.56$\pm$0.25
& 42.07$\pm$0.11
& 74.57$\pm$0.28
& 67.95$\pm$0.26
& 45.38$\pm$0.12 \\
w/o $\mathcal{L}_{\mathrm{meas}}$
& 66.98$\pm$0.24
& 75.91$\pm$0.23
& 41.86$\pm$0.10
& 75.09$\pm$0.27
& 68.41$\pm$0.25
& 45.09$\pm$0.11 \\
w/o $\mathcal{L}_{\mathrm{beh}}$
& 66.84$\pm$0.25
& 75.83$\pm$0.24
& 41.93$\pm$0.11
& 74.96$\pm$0.28
& 68.30$\pm$0.25
& 45.16$\pm$0.12 \\
w/o Contrastive
& 65.78$\pm$0.28
& 74.93$\pm$0.26
& 42.55$\pm$0.13
& 73.91$\pm$0.30
& 67.47$\pm$0.27
& 45.78$\pm$0.14 \\
\midrule
Single Form
& 66.94$\pm$0.21
& 75.79$\pm$0.23
& 41.74$\pm$0.10
& 75.39$\pm$0.30
& 68.79$\pm$0.27
& 44.92$\pm$0.09 \\
Mean PF
& 67.56$\pm$0.24
& 76.22$\pm$0.23
& 41.63$\pm$0.09
& 75.61$\pm$0.29
& 68.93$\pm$0.27
& 44.81$\pm$0.08 \\
\midrule
\textbf{MACR}
& \textbf{67.77}$\pm$0.26
& \textbf{76.34}$\pm$0.23
& \textbf{41.53}$\pm$0.09
& \textbf{75.82}$\pm$0.31
& \textbf{69.06}$\pm$0.28
& \textbf{44.72}$\pm$0.07 \\
\bottomrule
\end{tabularx}
\vspace{-5pt}
\end{table*}

\subsection{Ablation Study}
To assess each component, we conduct ablation studies based on the NCD interaction function. The results are shown in Table~\ref{tab:complete_ablation}.

\subsubsection{Effect of Student Anchoring} 
We compare three alternatives against our response-reconstructed anchors: randomly initialized embeddings (Random Anchor), KC-level average-correct-rate profiles from source-domain responses (ACR-Profile Anchor), and textual student profiles generated by prompting an LLM with historical interactions (Text-Profile Anchor). Random Anchor yields the worst performance, confirming that student-side evidence is essential. Both ACR-Profile and Text-Profile anchors substantially outperform Random Anchor, but still lag behind MACR across all metrics (\textit{e.g.}, MACR improves AUC by 2.83 and 3.40 percentage points over ACR-Profile and Text-Profile anchors on XES3G5M, and by 2.51 and 3.00 percentage points on NIPS34), indicating that coarse KC-level statistics and textual profiles miss fine-grained behavioral variation that our continuous anchors preserve.

\subsubsection{Effect of Exercise Recalibration} We ablate four variants: removing the KC-aware attention (w/o KC Attention), removing the measurement-level or behavior-level contrastive objective individually (w/o \(\mathcal{L}_{\mathrm{meas}}\), w/o \(\mathcal{L}_{\mathrm{beh}}\)), and removing both (w/o Contrastive). Table~\ref{tab:complete_ablation} shows that w/o KC Attention leads to a clear performance drop, confirming that aligning exercise stems with explicit KC semantics is important. Removing either contrastive objective also degrades performance, and removing both (w/o Contrastive) leads to the largest drop within this group. This indicates that both measurement-level and behavior-level contrastive objectives help correct surface-similarity bias, and that relying solely on response reconstruction leaves the model vulnerable to LLM-induced artifacts.

\subsubsection{Effect of Parallel-Form Inference} We compare two strategies against MACR: Single Form, which uses only the original phrasing; and Mean PF, which uniformly averages predictions across all $T{+}1$ forms in $\mathcal{V}_j$. Single Form performs the lowest among the inference variants, confirming that relying on a single phrasing is sensitive to wording fluctuations. Mean PF improves over Single Form by aggregating multiple variants, but still underperforms MACR. The gap indicates that uniform averaging is suboptimal when certain generated variants deviate in quality, whereas student--exercise-level reliability-weighted aggregation better suppresses inconsistent predictions.

\subsection{Diagnostic Behavior Analysis}

\begin{figure}[t]
    \centering
    \includegraphics[width=\columnwidth]{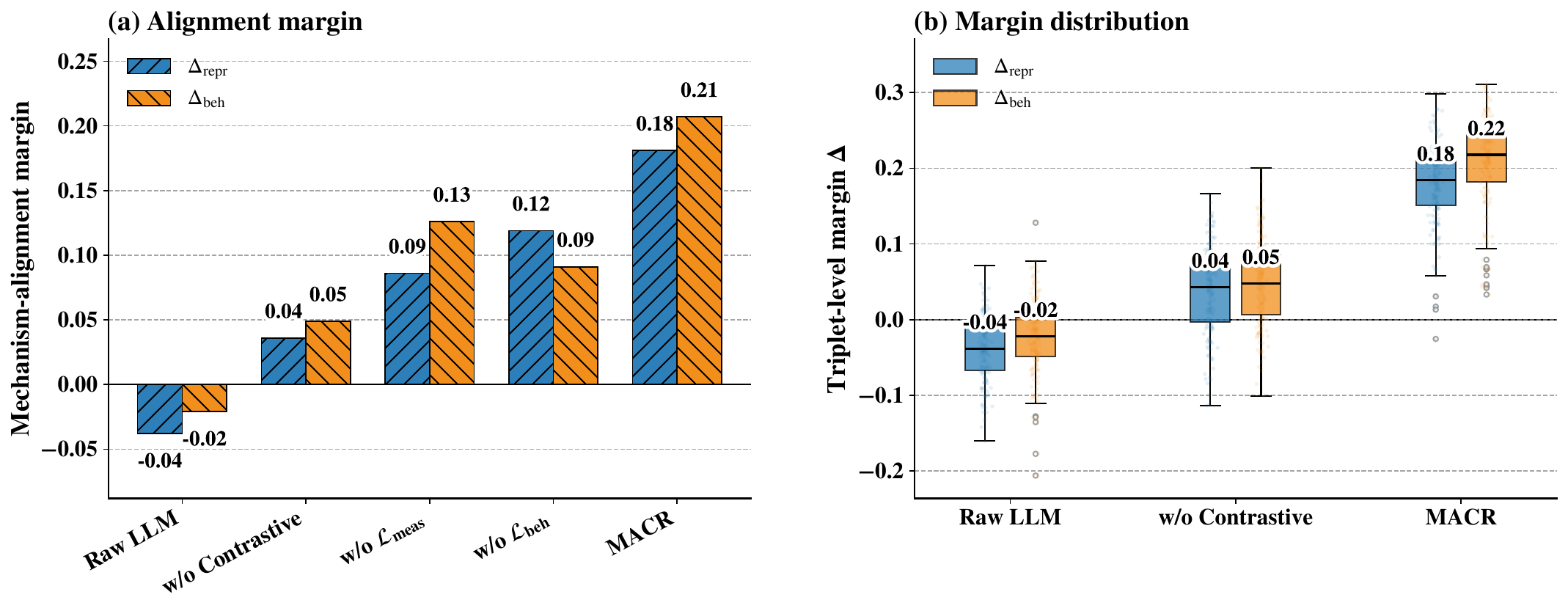}
    \caption{Surface-bias reduction. MACR improves mechanism alignment in both measurement and behavior spaces.}
    \label{fig:bias_reduction}
    \vspace{-8pt}
\end{figure}

\subsubsection{Surface-Bias Reduction Analysis} 
To examine whether MACR corrects surface-similarity bias, we construct for each unseen cold-start exercise $e_j \in \mathcal{E}^t$ a verified evaluation triplet $(e_j, e_j^+, e_j^-)$ (strictly disjoint from the source-domain training set $\mathcal{E}^s$), where $e_j^+$ is mechanism-equivalent but lexically divergent and $e_j^-$ is surface-similar but cognitively distinct.
A mechanism-aligned diagnostic space should place $e_j$ closer to $e_j^+$ than to $e_j^-$. We evaluate this alignment in both the exercise representation space and the induced student behavior space. Let $\mathbf{f}_j$ denote the $L_2$-normalized exercise representation---specifically, the projected measurement-variable vector $\mathbf{m}_j$ in the measurement space for calibrated models, and the uncalibrated semantic feature $z_j/\|z_j\|_2$ prior to measurement projection for Raw LLM. Grounded in the cosine similarity of $\mathbf{f}_j$ and the behavioral distance $D_b(e_j,e_{j'})$ in Eq.~\eqref{eq5}--\eqref{eq:beh_dist}, we define the representation-level and behavior-level alignment margins as
\begin{equation}
\label{eq:alignment_margins}
\begin{aligned}
\Delta_{\mathrm{repr}}(e_j) &= \mathbf{f}_j^\top\mathbf{f}_j^+ - \mathbf{f}_j^\top\mathbf{f}_j^-, \\
\Delta_{\mathrm{beh}}(e_j) &= \sqrt{D_b(e_j,e_j^-)} - \sqrt{D_b(e_j,e_j^+)},
\end{aligned}
\end{equation}
where a larger positive margin indicates stronger mechanism alignment. As shown in Fig.~\ref{fig:bias_reduction}(a), raw LLM representations yield negative margins ($\Delta_{\text{repr}} = -0.04, \Delta_{\text{beh}} = -0.02$), indicating that surface lexical similarity dominates uncalibrated priors. The w/o Contrastive variant only partially alleviates this, and removing either $\mathcal{L}_{\mathrm{meas}}$ or $\mathcal{L}_{\mathrm{beh}}$ weakens alignment in the corresponding space. Fig.~\ref{fig:bias_reduction}(b) further shows that MACR systematically shifts the triplet-level margin distributions toward the positive region, confirming that behavior-grounded contrastive recalibration effectively mitigates surface-similarity bias.

\begin{figure}[t]
    \centering
    \includegraphics[width=\columnwidth]{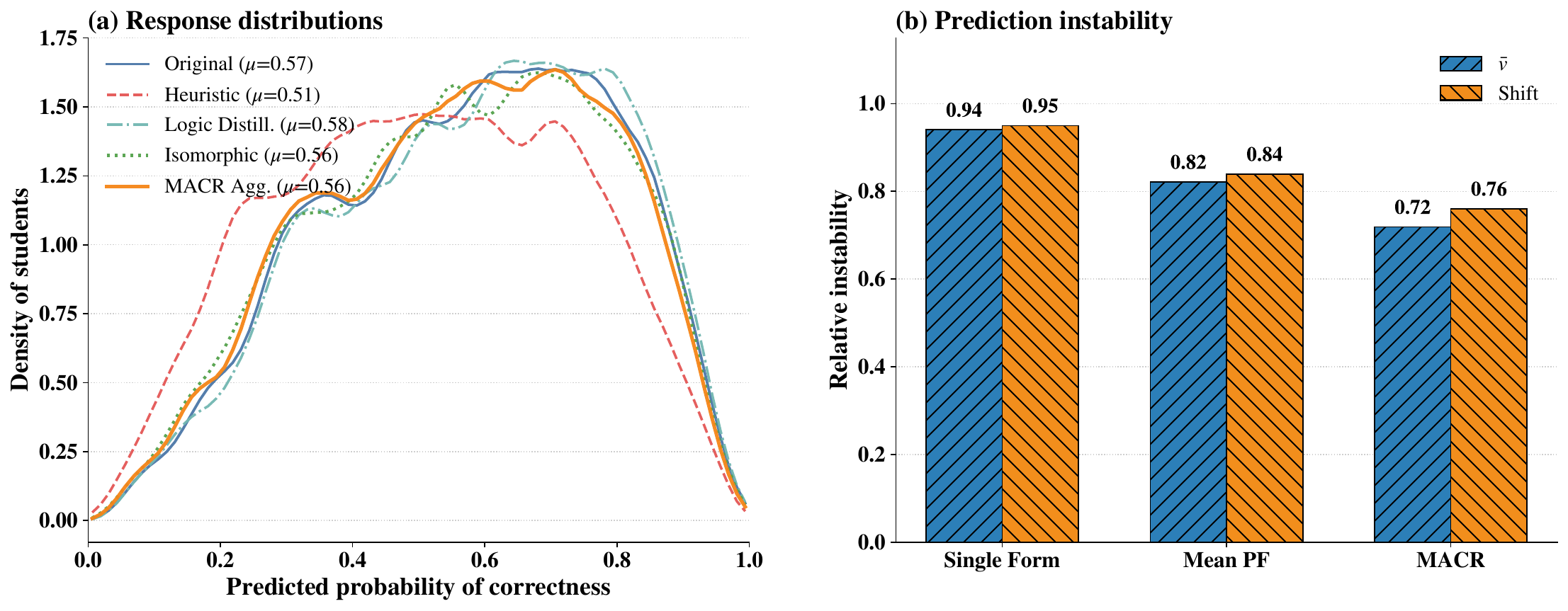}
    \caption{Parallel-form reliability and prediction stability analysis.}
    \label{fig:parallel_form}
    \vspace{-8pt}
\end{figure}

\begin{figure}[t]
    \centering
    \includegraphics[width=\columnwidth]{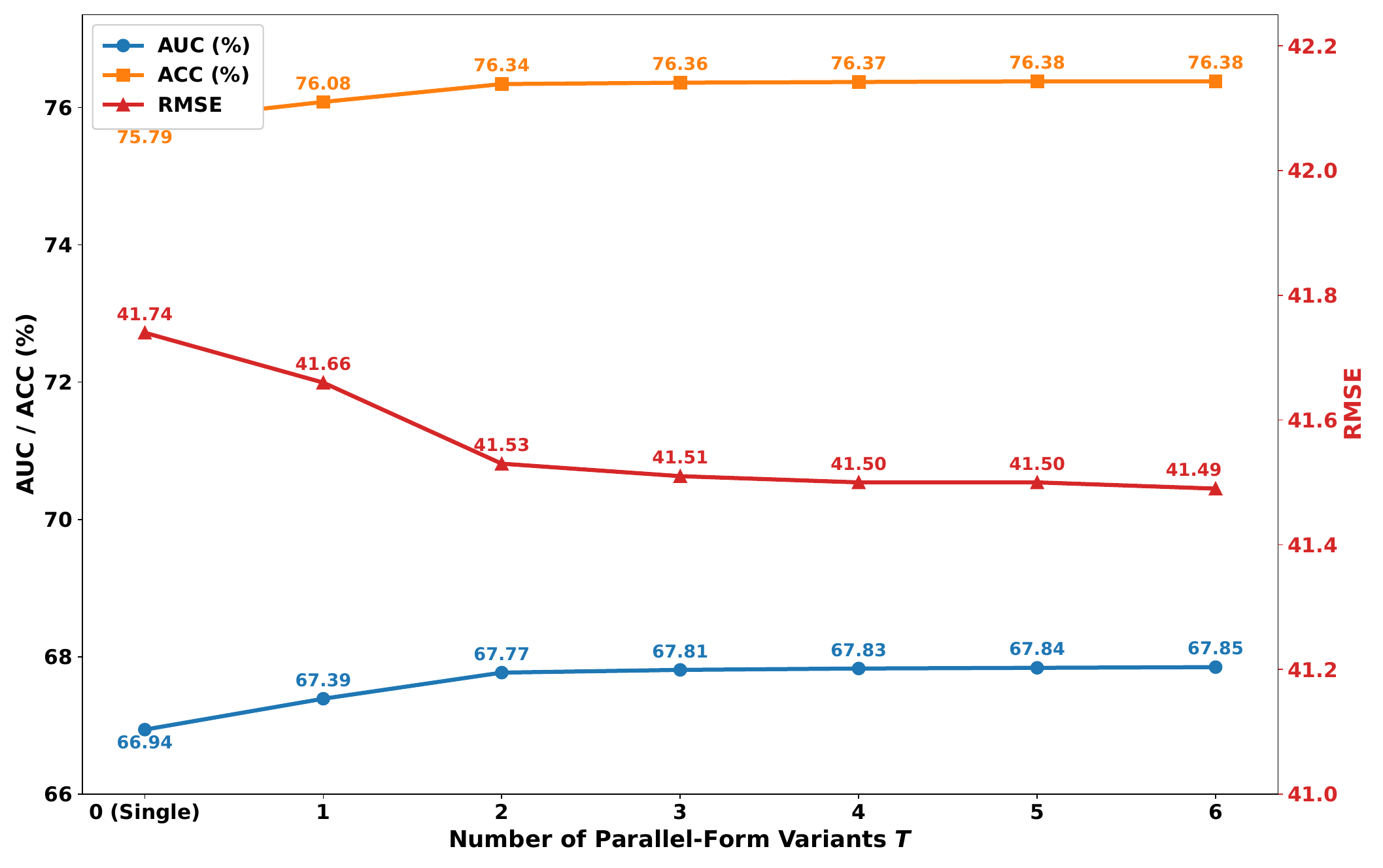}
    \caption{Effect of the parallel-form variant count $T$. Diagnostic performance improves and gradually stabilizes after $T=2$ (\textit{i.e.}, $T{+}1=3$ forms in total).}
    \label{fig:number_of_parallel}
    \vspace{-8pt}
\end{figure}

\subsubsection{Parallel-Form Reliability Analysis} 
We first examine how individual parallel variants affect student-wise response distributions. As illustrated in Fig.~\ref{fig:parallel_form}(a), while the Original stem ($\mu=0.57$), Logic Distillation ($\mu=0.58$), and Isomorphic ($\mu=0.56$) variants induce closely aligned probability densities, the Heuristic variant ($\mu=0.51$) exhibits a noticeable leftward shift due to wording-induced perturbation. By down-weighting deviating variants via Eq.~\eqref{eq:reliability_weight}, MACR Aggregation ($\mu=0.56$) resists the outlier phrasing and recovers a stable consensus distribution.

\subsubsection{Prediction Stability Analysis} 
To quantitatively assess stability across varying form availability, we perform $R$ bootstrap form-subset resampling trials for each target exercise $e_j\in\mathcal{E}^t$ from its candidate pool $\mathcal{V}_j$. Let $\hat{\mathbf{p}}_{j,m}^{(r)}\in[0,1]^N$ denote the student-wise prediction vector of strategy $m\in\{\text{Single Form}, \text{Mean PF}, \text{MACR}\}$ in trial $r$, with trial-averaged mean $\bar{\mathbf{p}}_{j,m}=\frac{1}{R}\sum_{r=1}^R\hat{\mathbf{p}}_{j,m}^{(r)}$. We define the exercise-level output variance $V_m(e_j)$ and pairwise L1 prediction shift $S_m(e_j)$ across trials as
\begin{equation}
\label{eq:instability_metrics}
\begin{aligned}
V_m(e_j) &= \frac{1}{NR}\sum_{r=1}^{R}\big\|\hat{\mathbf{p}}_{j,m}^{(r)}-\bar{\mathbf{p}}_{j,m}\big\|_2^2, \\
S_m(e_j) &= \frac{2}{NR(R-1)}\sum_{1\le r<s\le R}\big\|\hat{\mathbf{p}}_{j,m}^{(r)}-\hat{\mathbf{p}}_{j,m}^{(s)}\big\|_1,
\end{aligned}
\end{equation}
and normalize both by each exercise's maximum single-form deviation upper bound ($V_{\max}(e_j)$ and $S_{\max}(e_j)$) across $\mathcal{E}^t$ to obtain the relative instability metrics $\bar{v}$ and $\mathrm{Shift}\in[0,1]$. As shown in Fig.~\ref{fig:parallel_form}(b), Single Form suffers from high relative instability ($\bar{v}=0.94$, $\mathrm{Shift}=0.95$). Mean PF moderately reduces this sensitivity, whereas MACR achieves the lowest relative variance ($0.72$) and shift ($0.76$), confirming that reliability-weighted aggregation yields more stable zero-shot diagnoses.

\subsubsection{Sensitivity Analysis of the Number of Variants}
We further evaluate the sensitivity of MACR to the number of generated variants by varying $T$ from $0$ (Single Form) to $6$. As shown in Fig.~\ref{fig:number_of_parallel}, the performance gains are most pronounced from $T=0$ to $T=2$, and then gradually saturate for $T>2$. Considering both diagnostic accuracy and inference cost, we set $T=2$ (\textit{i.e.}, a pool of $T{+}1=3$ forms including the original) as the default.

\subsection{Practical Analysis}

\begin{figure*}[t]
    \centering
    \vspace{-5pt}
    \includegraphics[width=\textwidth, height=3.7cm]{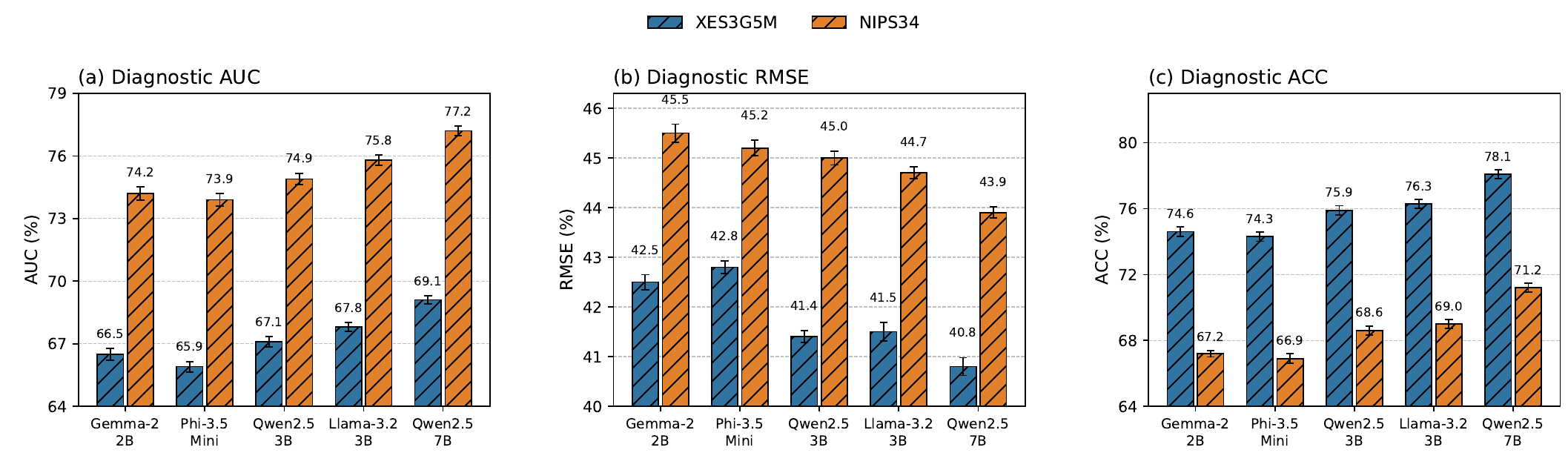}
    \caption{Generalization of MACR across different LLM backbones.}
    \label{fig:backbone_generalization}
    \vspace{-8pt}
\end{figure*}

\subsubsection{Generalization across LLM Backbones} 
To examine whether MACR depends on a specific language model, we replace its semantic encoder with five instruction-tuned backbones of varying sizes and families. All variants share the same training configuration with backbone-specific representations projected into a common measurement space. As shown in Fig.~\ref{fig:backbone_generalization}, MACR maintains competitive performance across all five backbones. These results suggest that MACR effectively leverages diverse LLM representations, with its diagnostic performance shaped by both backbone capacity and behavior-grounded recalibration. 
Notably, stronger backbones (\textit{e.g.}, Qwen2.5-7B) can even exceed the Oracle reference in Table~\ref{tab:overall_performance}. This is because the Oracle estimates free exercise parameters $\phi_j$ for each target item in isolation from its 80\% response split---making it susceptible to sample sparsity and response noise---and evaluates a single static parameterization $\mathcal{G}_\psi(\mathbf{a}_i, \phi_j)$. In contrast, MACR regularizes $\phi_j$ through cross-exercise semantic priors and contrastive recalibration, while its Stage~3 parallel-form aggregation forms a reliability-weighted mixture $\sum_{t=0}^T \alpha_{ij}^{(t)} \mathcal{G}_\psi(\mathbf{a}_i, \phi_j^{(t)})$ that reduces prediction variance beyond single-point CDM evaluation.

\begin{table}[t]
\centering
\caption{End-to-end latency for one cold-start exercise under different student population sizes.}
\vspace{-3pt}
\label{tab:inference_efficiency}
\scriptsize
\setlength{\tabcolsep}{2.5pt}
\renewcommand{\arraystretch}{1.10}
\resizebox{\columnwidth}{!}{
\begin{tabular}{lcccc}
\toprule
\textbf{Method}
& \textbf{0.5K}
& \textbf{2K}
& \textbf{5K}
& \textbf{11.5K} \\
\midrule
NCD
& 0.004$\pm$0.0004
& 0.007$\pm$0.0005
& 0.012$\pm$0.0008
& 0.024$\pm$0.0014 \\

LMCD
& 0.86$\pm$0.03
& 3.09$\pm$0.08
& 7.55$\pm$0.14
& 17.18$\pm$0.27 \\

MACR ($T=2$)
& 0.286$\pm$0.006
& 0.291$\pm$0.007
& 0.298$\pm$0.007
& 0.316$\pm$0.009 \\
\bottomrule
\end{tabular}
}
\vspace{-3pt}
\end{table}

\subsubsection{Inference Efficiency} 
To evaluate the efficiency of MACR, we evaluate the end-to-end latency for predicting the complete student-wise response distribution of one cold-start exercise. After 10 warm-up runs, we measure 100 exercises over five repeated runs, covering online LLM encoding, exercise recalibration, reliability aggregation, and student prediction (offline parallel-form generation and disk I/O excluded). As shown in Table~\ref{tab:inference_efficiency}, NCD achieves the lowest latency due to its lightweight neural interaction. LMCD requires student-conditioned LLM processing, causing its latency to increase from 0.86 to 17.18 seconds as the population grows from 500 to 11,500. In contrast, MACR performs LLM computation for a fixed number of exercise forms and predicts all student responses through batched matrix interaction; its latency increases only from 0.286 to 0.316 seconds, roughly $54.4\times$ faster than LMCD at the largest scale. This confirms MACR's scalability for population-level diagnosis.

\subsection{Limitations of Direct In-Context Prompting (Direct-LLM)} 
\label{Direct-LLM}
Table~\ref{tab:overall_performance} first reveals the clear limitations of employing an LLM as a direct zero-shot diagnostician via in-context prompting. Although Direct-LLM exploits pre-trained semantic priors over exercise stems and historical logs, it still lags behind CDM-grounded methods in performance. Even lightweight pretrained encoders (BERT, RoBERTa, and BGE) paired with MIRT or NCD outperform Direct-LLM by 9.17--11.19 percentage points in AUC on NIPS34 (and up to 5.25 percentage points on XES3G5M), while MACR achieves decisive gains of 7.12\% / 5.92\% in AUC on XES3G5M and 13.36\% / 13.40\% on NIPS34 (under MIRT / NCD), accompanied by large RMSE reductions from 46.85 to 41.03 / 41.53 on XES3G5M and from 50.45 to 44.64 / 44.72 on NIPS34. This pronounced gap empirically validates the \emph{Language-Centric Cognitive Fallacy} from two aspects: first, serializing a student's interaction history into a bounded textual context window discards global collaborative patterns and compresses fine-grained proficiency differences across hundreds of logs; second, predicting responses directly in language space suffers from surface-similarity bias and severe probability miscalibration. Specifically, raw LLM next-token probabilities exhibit extreme overconfidence (clustering sharply near $>0.9$ or $<0.1$) and fail to induce the smooth, continuous proficiency distributions characteristic of psychometric models, leading to Direct-LLM's degraded ACC (70.12\% and 58.15\%) and elevated RMSE (46.85 and 50.45). These findings confirm that LLMs should serve as calibrated providers of exercise measurement variables rather than direct end-to-end diagnosticians.

\section{Conclusion}
We identified the language-centric cognitive fallacy in LLM-based zero-shot diagnosis, which manifests as textual compression of student evidence and surface-similarity bias in exercise representations. To address these issues, we proposed MACR for zero-shot cognitive diagnosis, combining continuous student anchoring, behavior-grounded exercise recalibration, and parallel-form reliability aggregation. Experiments on two real-world datasets demonstrate improved diagnostic performance, reduced surface-similarity bias, and enhanced robustness to wording variations. Future work will investigate broader cross-domain settings.

\bibliographystyle{IEEEtran}
\bibliography{references}

\begin{thebibliography}{10}
\providecommand{\url}[1]{#1}
\csname url@samestyle\endcsname
\providecommand{\newblock}{\relax}
\providecommand{\bibinfo}[2]{#2}
\providecommand{\BIBentrySTDinterwordspacing}{\spaceskip=0pt\relax}
\providecommand{\BIBentryALTinterwordstretchfactor}{4}
\providecommand{\BIBentryALTinterwordspacing}{\spaceskip=\fontdimen2\font plus
\BIBentryALTinterwordstretchfactor\fontdimen3\font minus
  \fontdimen4\font\relax}
\providecommand{\BIBforeignlanguage}[2]{{%
\expandafter\ifx\csname l@#1\endcsname\relax
\typeout{** WARNING: IEEEtran.bst: No hyphenation pattern has been}%
\typeout{** loaded for the language `#1'. Using the pattern for}%
\typeout{** the default language instead.}%
\else
\language=\csname l@#1\endcsname
\fi
#2}}
\providecommand{\BIBdecl}{\relax}
\BIBdecl

\bibitem{dina_ref}
B.~W. Junker and K.~Sijtsma, ``Cognitive assessment models with few
  assumptions, and connections with nonparametric item response theory,''
  \emph{Applied Psychological Measurement}, vol.~25, no.~3, pp. 258--272, 2001.

\bibitem{decarlo2011cognitive}
L.~T. DeCarlo, \emph{Cognitive Diagnosis Models}.\hskip 1em plus 0.5em minus
  0.4em\relax Cambridge University Press, 2011.

\bibitem{ncd_ref}
F.~Wang, Q.~Liu, E.~Chen, Z.~Huang, Y.~Chen, Y.~Yin, Z.~Huang, and S.~Wang,
  ``Neural cognitive diagnosis for intelligent education systems,'' in
  \emph{AAAI}, 2020, pp. 6153--6161.

\bibitem{huang2019enriching}
Z.~Huang, Q.~Liu, E.~Chen, H.~Zhao, M.~Gao, G.~Wei, Y.~Su, and G.~Hu,
  ``Enriching educational knowledge graphs for recommendation,'' in
  \emph{CIKM}, 2019, pp. 2467--2470.

\bibitem{bi2020quality}
H.~Bi, H.~Ma, Z.~Huang, Q.~Liu, E.~Chen, Y.~Su, and S.~Wang, ``Quality meets
  diversity: A model-agnostic framework for computerized adaptive testing,'' in
  \emph{CIKM}, 2020, pp. 25--34.

\bibitem{corbett1994knowledge}
A.~T. Corbett and J.~R. Anderson, ``Knowledge tracing: Modeling the acquisition
  of procedural knowledge,'' \emph{User Modeling and User-Adapted Interaction},
  vol.~4, no.~4, pp. 253--278, 1994.

\bibitem{piech2015deep}
C.~Piech, J.~Bassen, J.~Huang, S.~Ganguli, M.~Sahami, L.~J. Guibas, and
  J.~Sohl-Dickstein, ``Deep knowledge tracing,'' in \emph{NeurIPS}, vol.~28,
  2015.

\bibitem{zhang2017dynamic}
J.~Zhang, X.~Shi, I.~King, and D.-Y. Yeung, ``Dynamic key-value memory networks
  for knowledge tracing,'' in \emph{WWW}, 2017, pp. 765--774.

\bibitem{ghosh2020context}
A.~Ghosh, N.~Heffernan, and A.~S. Lan, ``Context-aware attentive knowledge
  tracing,'' in \emph{SIGKDD}, 2020, pp. 2330--2339.

\bibitem{2024Dual}
S.~Wang, F.~Yuan, K.~Wang, X.~Yang, X.~Zhang, and M.~Wang, ``Dual-state
  personalized knowledge tracing with emotional incorporation,'' \emph{IEEE
  Transactions on Knowledge and Data Engineering}, 2024.

\bibitem{2025Learning}
S.~Wang, X.~Zhang, X.~Yang, X.~Zhang, and K.~Wang, ``Learning states enhanced
  knowledge tracing: Simulating the diversity in real-world learning process,''
  \emph{Expert Systems with Applications}, vol. 274, 2025.

\bibitem{gao2023techcd}
W.~Gao, H.~Wang, Q.~Liu, F.~Wang, X.~Lin, L.~Yue, Z.~Zhang, R.~Lv, and S.~Wang,
  ``Leveraging transferable knowledge concept graph embedding for cold-start
  cognitive diagnosis,'' in \emph{SIGIR}, 2023.

\bibitem{LRCD}
S.~Liu, Z.~Zhou, Y.~Liu, J.~Zhang, and H.~Qian, ``Language representation
  favored zero-shot cross-domain cognitive diagnosis,'' in \emph{SIGKDD}, 2025.

\bibitem{LMCD}
X.~Chen, J.~Zhang, T.~Zhou, and F.~Zhang, ``Llm-cdm: A large language model
  enhanced cognitive diagnosis for intelligent education,'' in \emph{IEEE
  Access}, 2025.

\bibitem{brown2020language}
T.~B. Brown, B.~Mann, N.~Ryder, M.~Subbiah, J.~Kaplan, P.~Dhariwal,
  A.~Neelakantan, P.~Shyam, G.~Sastry, A.~Askell \emph{et~al.}, ``Language
  models are few-shot learners,'' in \emph{NeurIPS}, vol.~33, 2020, pp.
  1877--1901.

\bibitem{touvron2023llama}
H.~Touvron, L.~Martin, K.~Stone, P.~Albert, A.~Almahairi, Y.~Babaei,
  N.~Bashlykov, S.~Batra, P.~Bhargava, S.~Bhosale \emph{et~al.}, ``Llama 2:
  Open foundation and fine-tuned chat models,'' \emph{arXiv preprint
  arXiv:2307.09288}, 2023.

\bibitem{dubey2024llama}
A.~Dubey, A.~Jauhri, A.~Pandey, A.~Kadian, A.~Al-Dahle, A.~Letman, A.~Mathur,
  A.~Schelten, A.~Yang, A.~Fan \emph{et~al.}, ``The llama 3 herd of models,''
  \emph{arXiv preprint arXiv:2407.21783}, 2024.

\bibitem{KCD}
Z.~Dong, J.~Chen, and F.~Wu, ``Knowledge is power: Harnessing large language
  models for enhanced cognitive diagnosis,'' in \emph{AAAI}, 2025.

\bibitem{mccoy2019right}
R.~T. McCoy, E.~Pavlick, and T.~Linzen, ``Right for the wrong reasons:
  Diagnosing syntactic heuristics in natural language inference,'' in
  \emph{ACL}, 2019, pp. 3428--3448.

\bibitem{geirhos2020shortcut}
R.~Geirhos, J.-H. Jacobsen, C.~Michaelis, R.~Zemel, W.~Brendel, M.~Bethge, and
  F.~A. Wichmann, ``Shortcut learning in deep neural networks,'' \emph{Nature
  Machine Intelligence}, vol.~2, no.~11, pp. 665--673, 2020.

\bibitem{niven2019probing}
T.~Niven and H.-Y. Kao, ``Probing neural network comprehension of natural
  language arguments,'' in \emph{ACL}, 2019, pp. 4658--4664.

\bibitem{rasch1960probabilistic}
G.~Rasch, \emph{Probabilistic Models for Some Intelligence and Attainment
  Tests}.\hskip 1em plus 0.5em minus 0.4em\relax Danish Institute for
  Educational Research, 1960.

\bibitem{reckase2009multidimensional}
M.~D. Reckase, \emph{Multidimensional Item Response Theory}.\hskip 1em plus
  0.5em minus 0.4em\relax Springer, 2009.

\bibitem{wang2020kancd}
F.~Wang, Q.~Liu, E.~Chen, Z.~Huang, Y.~Yin, Z.~Huang, and S.~Wang, ``Knowledge
  association neural cognitive diagnosis,'' in \emph{AAAI}, 2020.

\bibitem{gao2021rcd}
W.~Gao, Q.~Liu, Z.~Huang, E.~Chen, Y.~Yin, H.~Bi, and S.~Wang, ``Rcd: Relation
  map driven cognitive diagnosis for intelligent education systems,'' in
  \emph{SIGIR}, 2021, pp. 501--510.

\bibitem{0TypiCD}
S.~Wang, Y.~Ye, X.~Yang, P.~Wang, M.~Wang, and X.~Zhang, ``Typicd: Cognitive
  diagnosis via problem-type-guided bias correction,'' \emph{IEEE Transactions
  on Knowledge and Data Engineering}, vol.~38.

\bibitem{2024Boosting}
S.~Wang, Z.~Zeng, X.~Yang, K.~Xu, and X.~Zhang, ``Boosting neural cognitive
  diagnosis with student's affective state modeling,'' \emph{Proceedings of the
  AAAI Conference on Artificial Intelligence}, vol.~38, no.~1, pp. 620--627,
  2024.

\bibitem{2023Self}
S.~Wang, Z.~Zeng, X.~Yang, and X.~Zhang, ``Self-supervised graph learning for
  long-tailed cognitive diagnosis,'' \emph{Proceedings of the AAAI Conference
  on Artificial Intelligence}, vol.~37, no.~1, pp. 110--118, 2023.

\bibitem{yao2023noninteractive}
F.~Yao, Q.~Liu, M.~Hou, S.~Tong, Z.~Huang, E.~Chen, J.~Sha, and S.~Wang,
  ``Exploiting non-interactive exercises in cognitive diagnosis,'' in
  \emph{IJCAI}, 2023.

\bibitem{wang2025dynamic}
F.~Wang, X.~Xu, Y.~Gou, J.~Sun, W.~Cui, and F.~Meng, ``Dynamic neural transfer
  for domain-level zero-shot cognitive diagnosis,'' in \emph{Advanced
  Intelligent Computing Technology and Applications}, 2025.

\bibitem{devlin2019bert}
J.~Devlin, M.-W. Chang, K.~Lee, and K.~Toutanova, ``Bert: Pre-training of deep
  bidirectional transformers for language understanding,'' in \emph{ACL}, 2019,
  pp. 4171--4186.

\bibitem{liu2019roberta}
Y.~Liu, M.~Ott, N.~Goyal, J.~Du, M.~Joshi, D.~Chen, O.~Levy, M.~Lewis,
  L.~Zettlemoyer, and V.~Stoyanov, ``Roberta: A robustly optimized bert
  pretraining approach,'' \emph{arXiv preprint arXiv:1907.11692}, 2019.

\bibitem{chen2024bge}
J.~Chen, S.~Xiao, P.~Zhang, K.~Luo, D.~Lian, and Z.~Liu, ``Bge m3-embedding:
  Multi-lingual, multi-functionality, multi-granularity text embeddings through
  self-knowledge distillation,'' \emph{arXiv preprint arXiv:2402.03216}, 2024.

\bibitem{ma2025llmszero}
H.~Ma, C.~Wang, S.~Song, S.~Yang, L.~Zhang, and X.~Zhang, ``Large language
  models are zero-shot cross-domain diagnosticians in cognitive diagnosis,''
  \emph{Frontiers of Digital Education}, 2025.

\bibitem{oord2018representation}
A.~v.~d. Oord, Y.~Li, and O.~Vinyals, ``Representation learning with
  contrastive predictive coding,'' \emph{arXiv preprint arXiv:1807.03748},
  2018.

\bibitem{chen2020simple}
T.~Chen, S.~Kornblith, M.~Norouzi, and G.~Hinton, ``A simple framework for
  contrastive learning of visual representations,'' in \emph{ICML}, 2020, pp.
  1597--1607.

\bibitem{khosla2020supervised}
P.~Khosla, P.~Teterwak, C.~Wang, A.~Sarna, Y.~Tian, P.~Isola, A.~Maschinot,
  C.~Liu, and D.~Krishnan, ``Supervised contrastive learning,'' in
  \emph{NeurIPS}, vol.~33, 2020, pp. 18\,661--18\,673.

\bibitem{wei2022chain}
J.~Wei, X.~Wang, D.~Schuurmans, M.~Bosma, B.~Ichter, F.~Xia, E.~Chi, Q.~Le, and
  D.~Zhou, ``Chain-of-thought prompting elicits reasoning in large language
  models,'' in \emph{NeurIPS}, vol.~35, 2022, pp. 24\,824--24\,837.

\bibitem{wang2022self}
X.~Wang, J.~Wei, D.~Schuurmans, Q.~Le, E.~Chi, S.~Narang, A.~Chowdhery, and
  D.~Zhou, ``Self-consistency improves chain of thought reasoning in language
  models,'' in \emph{ICLR}, 2023.

\bibitem{chen2023universal}
X.~Chen, K.~Zhou, N.~Sch{\"a}rli, D.~Zhou, and E.~H. Chi, ``Universal
  self-consistency for large language model generation,'' in \emph{EMNLP},
  2023, pp. 4712--4728.

\bibitem{chen2024self_para}
Y.~Chen, D.~Yang, and K.~Narasimhan, ``Self-paraphrasing improves
  generalization of large language models,'' in \emph{ACL}, 2024.

\bibitem{cronbach1951coefficient}
L.~J. Cronbach, ``Coefficient alpha and the internal structure of tests,''
  \emph{Psychometrika}, vol.~16, no.~3, pp. 297--334, 1951.

\bibitem{haertel2006reliability}
E.~H. Haertel, ``Reliability,'' in \emph{Educational Measurement}, 4th~ed.,
  R.~L. Brennan, Ed.\hskip 1em plus 0.5em minus 0.4em\relax American Council on
  Education and Praeger, 2006, pp. 65--110.

\bibitem{lord1980applications}
F.~M. Lord, \emph{Applications of Item Response Theory to Practical Testing
  Problems}.\hskip 1em plus 0.5em minus 0.4em\relax Lawrence Erlbaum
  Associates, 1980.

\bibitem{li2024relicd}
X.~Li, Q.~Liu, Z.~Huang, E.~Chen, and S.~Wang, ``Relicd: A reliable cognitive
  diagnosis framework for noisy student response data,'' in \emph{AAAI}, 2024.

\bibitem{kendall2017uncertainties}
A.~Kendall and Y.~Gal, ``What uncertainties do we need in bayesian deep
  learning for computer vision?'' in \emph{NeurIPS}, vol.~30, 2017.

\bibitem{guo2017calibration}
C.~Guo, G.~Pleiss, Y.~Sun, and K.~Q. Weinberger, ``On calibration of modern
  neural networks,'' in \emph{ICML}, 2017, pp. 1321--1330.

\bibitem{reimers2019sentence}
N.~Reimers and I.~Gurevych, ``Sentence-bert: Sentence embeddings using siamese
  bert-networks,'' in \emph{EMNLP}, 2019, pp. 3982--3992.

\bibitem{vaswani2017attention}
A.~Vaswani, N.~Shazeer, N.~Parmar, J.~Uszkoreit, L.~Jones, A.~N. Gomez,
  L.~Kaiser, and I.~Polosukhin, ``Attention is all you need,'' in
  \emph{NeurIPS}, vol.~30, 2017.

\bibitem{radford2021learning}
A.~Radford, J.~W. Kim, C.~Hallacy, A.~Ramesh, G.~Goh, S.~Agarwal, G.~Sastry,
  A.~Askell, P.~Mishkin, J.~Clark \emph{et~al.}, ``Learning transferable visual
  models from natural language supervision,'' in \emph{ICML}, 2021, pp.
  8748--8763.

\end{thebibliography}

\end{document}